\documentclass[10pt,twocolumn,letterpaper]{article}

\usepackage[pagenumbers]{cvpr} %

\usepackage{graphicx}
\usepackage{amsmath}
\usepackage{amssymb}
\usepackage{booktabs}
\usepackage{multirow}
\usepackage{xcolor}
\usepackage{colortbl}
\definecolor{upbeatrow}{HTML}{DDF3EF}
\usepackage{xspace}
\usepackage{pifont}
\newcommand{\ours}{UpBeat\xspace}

\newcommand{\cmark}{\ding{51}}
\newcommand{\xmark}{\ding{55}}

\makeatletter\patchcmd{\@maketitle}{\vskip .375in}{\vskip .2in}{}{}\makeatother

\definecolor{cvprblue}{rgb}{0.21,0.49,0.74}
\usepackage[pagebackref,breaklinks,colorlinks,allcolors=cvprblue]{hyperref}

\def\confName{CVPR}
\def\confYear{2027}

\title{UpBeat: Learning to Move Without Looking Ahead for Streaming Co-Speech Motion Generation}

\author{Md Mubtasim Ahasan$^{1}$ \quad Pranjal Kumar Nandi$^{2\dagger}$ \quad Aman Chadha$^{3\ddagger}$\\
Amin Ahsan Ali$^{1}$ \quad Md Mofijul Islam$^{3\ddagger\S}$ \quad A K M Mahbubur Rahman$^{1\S}$\\[0.1em]
{\small $^{1}$Center for Computational \& Data Sciences, Independent University, Bangladesh}\\
{\small $^{2}$Therap (BD) Ltd. \quad $^{3}$Amazon GenAI}\\
{\small \url{https://github.com/mubtasimahasan/UpBeat}}
}

\begin{document}
\maketitle
{\renewcommand{\thefootnote}{}\footnotetext{\hspace{-1.8em}$^{\dagger}$Work does not relate to position at Therap. \ $^{\ddagger}$Work does not relate to position at Amazon. \ $^{\S}$Equal supervision.}}
\begin{abstract}
Embodied agents use gestures while speaking and listening, and thus require online motion generation conditioned only on the observed speech. However, existing methods often leak future information through their speech encoding and motion decoding. A bidirectional encoder, such as HuBERT, run over the whole window, gives every frame access to later speech despite a causal mask, and a symmetric motion decoder makes each frame depend on motion generated after it. To measure such leaks, we propose an end-to-end look-ahead audit that replaces the audio after a cut point with noise and finds the first output frame that changes. Using this approach, we show that even state-of-the-art causal models depend on future speech, one of them by at least 6.9\,s. We also propose UpBeat, a streaming co-speech motion model with zero audio look-ahead, built on causally streamed speech representations and a causal residual-VQ motion decoder. To address the missing future context, we introduce on-policy privileged distillation, which trains UpBeat on its own guided rollouts with a token-level KL divergence to an offline teacher that observes the future speech context, while UpBeat observes only past speech. At inference, uncertainty-adaptive guidance lets the model rely more on speech when unsure what comes next. In addition, we build E3D-Online, an online conversational benchmark with speaking and listening subsets and a signed lead/lag timing metric. Our experiments show that on E3D-Online, UpBeat doubles the speech-motion retrieval accuracy of the strongest prior method, EMAGE (33.2\% vs.\ 16.6\%), although EMAGE observes 2\,s of future speech. It also removes the 67\,ms lag of our online baseline without distillation. On BEAT2, UpBeat outperforms StreamTalk run with zero look-ahead in FGD, and its beat consistency is closer to real motion than that of the offline EMAGE and LoM.
\end{abstract}

\section{Introduction}
\label{sec:intro}

\begin{figure}[t]
\centering
\includegraphics[width=\linewidth]{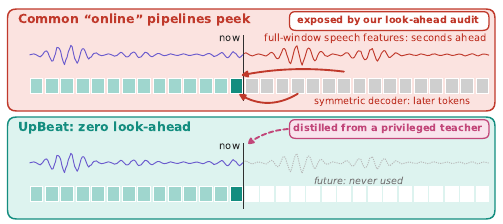}
\caption{Streaming co-speech motion must not use future speech. Top: our look-ahead audit shows that common ``online'' pipelines still use it, through full-window speech representations (seconds ahead) and through symmetric motion decoders with smoothing (later motion tokens). Bottom: \ours uses only the speech observed so far, and distillation from a teacher that observes future speech teaches it to anticipate.}
\label{fig:teaser}
\end{figure}

People move while they talk and while they listen.
Their hands, head and torso carry rhythm, emphasis and turn-taking cues, and these
movements are tightly timed to speech: the preparation of a gesture often begins
before the word it marks, so that its stroke lands on or just before the stressed
syllable~\cite{mcneill1992hand,terbeek2022timing}, much like the \emph{upbeat} before a musical downbeat.
Virtual humans, telepresence avatars and social robots take part in live
interaction, so they need a motion generator that runs \emph{while} speech is
produced or heard.
Such a generator is \emph{online}: the motion it emits at time $t$ may depend only on the audio up to $t$, because later audio does not exist yet.
A text-to-speech agent knows its own future speech and can afford a short look-ahead.
An agent driven by live human speech has no such future context: a telepresence
avatar must move as its user talks, and a listening agent must respond as its
partner speaks, so any look-ahead becomes a visible delay. We address this zero-look-ahead case. Systems called online can silently use future speech. We propose an end-to-end look-ahead audit that measures this hidden look-ahead, and build \ours so that no frame uses later audio.

Co-speech motion generation has advanced quickly, with masked token models~\cite{liu2024emage}, diffusion and flow models~\cite{chen2024diffsheg,liu2025gesturelsm} and language-model token generators~\cite{chen2025lom}.
However, these models are offline, as they condition on a whole speech clip at once.
Recent online methods use causal audio encoders and streamable motion tokenizers~\cite{saleem2026livegesture}, autoregressive models driven by spoken-dialogue systems~\cite{mughal2026miburi,superstar2026}, flow autoregression~\cite{liu2026gesturefar} and one-step causal flow students distilled from bidirectional teachers~\cite{lim2026gesto}.

Yet these approaches rarely verify the online claim end to end.
Our empirical investigations reveal three common design choices that leak future information into an ``online'' model (\cref{fig:teaser}).
(i) \emph{Speech representations.} A bidirectional speech encoder such as HuBERT~\cite{hsu2021hubert}, run once over a window and then masked causally, still gives every frame information about later speech: the model output changes when audio at least 6.9\,s later is altered (\cref{sec:audit}).
(ii) \emph{Chunking.} Chunk-causal generators let every frame access the whole chunk, a look-ahead of up to the chunk length (320\,ms in~\cite{lim2026gesto}).
(iii) \emph{Output.} Symmetric convolutional motion decoders and two-sided temporal smoothing make each output frame depend on motion tokens generated after it (0.47\,s for a standard decoder with smoothing).
None of these leaks is visible in the usual metrics, and together they can turn an online model into an offline one.
Earlier work noted the first leak for real-time avatars~\cite{dystream2025,echoavatar2026}. Our look-ahead audit (\cref{sec:lookahead}), applicable to any pipeline stage or
released system, perturbs the audio after a cut and finds the first output frame that changes, and quantifies all three leaks.
Closing the leaks, however, comes at a cost. An online model trained on streamed representations (our \emph{base}) has far worse speech-motion alignment than the same model with full-window representations, and its motion \emph{lags} the speech by 67\,ms.
An online model cannot observe the speech that comes next, so it must anticipate it.

To address these challenges, we propose \ours, a streaming co-speech motion model with zero audio look-ahead.
\ours generates residual-VQ motion tokens~\cite{zeghidour2021soundstream} autoregressively from streamed speech representations, decodes them with a causal decoder, and streams continuously.
Streamed representations close leak (i), token-by-token generation avoids chunking (ii), and the causal decoder closes (iii).
To recover what the online model loses, we introduce \emph{on-policy privileged distillation}: an offline teacher that observes the future speech the student lacks at test time~\cite{vapnik2009lupi,lopezpaz2016unifying} is distilled into the online student. The student samples its own rollouts at the deployed temperature with classifier-free guidance~\cite{ho2022cfg}, which mixes the predictions with and without speech, and is trained toward the teacher's guided token distribution on its own history.
On-policy distillation~\cite{ross2011dagger,agarwal2024gkd} usually compresses a costly teacher into a cheaper student: a guided music-token model into an unguided one~\cite{cideron2025diversity}, or, in GESTO~\cite{lim2026gesto}, a bidirectional flow-matching teacher into a one-step chunk-causal student that still sees 80 or 320\,ms chunks of future speech. Unlike these settings, our teacher matches the student's architecture and sampler and differs only in hearing the future. What distillation transfers is therefore \emph{anticipation}:
how the motion should prepare for speech that has not been heard yet. Future
speech accounts for about half of the distillation gain (\cref{sec:ablation}).
A fixed guidance scale trades speech alignment against smooth motion over the whole sequence. At inference, we make the guidance scale \emph{uncertainty-adaptive}: it rises
at frames where the student is uncertain and stays low elsewhere, so the model follows the speech more
closely when uncertain without making the rest of the motion jerky.

Our contributions are as follows:
\begin{itemize}\setlength{\itemsep}{0pt}\setlength{\parsep}{0pt}
\item We propose an end-to-end look-ahead audit that measures how far each stage of a system (speech representations, chunking, motion decoder, smoothing) reaches into the future, and use it to expose hidden look-ahead in common pipelines and released systems.
\item We build E3D-Online, an online conversational benchmark from Embody~3D~\cite{embody3d2025}, with speaking and listening subsets, audited look-ahead and a signed lead/lag metric, which shows that an online model without future speech lags.
\item We present \ours, a zero-look-ahead streaming model trained by on-policy privileged distillation from a teacher that observes future speech, with predict-ahead training and uncertainty-adaptive guidance.
\item We evaluate against five prior systems on two benchmarks, with ablations, a timing analysis and a user study. The appendix adds audit proofs (\cref{sec:supp_theory}), design history (\cref{sec:supp_history}) and negative results (\cref{sec:supp_ablation}).
\end{itemize}

\section{Related Work}
\label{sec:related}

\noindent\textbf{Co-Speech Motion Generation:}
After recurrent and adversarial gesture models~\cite{ginosar2019learning,yoon2020speech}, holistic models generate face, body and hands with VQ tokens (TalkSHOW~\cite{yi2023talkshow}, EMAGE~\cite{liu2024emage}), diffusion and shortcut flows~\cite{chen2024diffsheg,liu2025gesturelsm}, state-space models~\cite{xu2024mambatalk}, retrieval~\cite{mughal2025rag} or a multimodal language model (LoM~\cite{chen2025lom}).
All of them condition on the full speech clip and are therefore offline.
BEAT and BEAT2~\cite{liu2022beat,liu2024emage} are monologue benchmarks; Embody~3D~\cite{embody3d2025} has no online protocol, and PolySLGen~\cite{lin2026polyslgen} predicts a participant's next reaction from past group context, not live audio.

\noindent\textbf{Online and Streaming Motion Generation:}
LiveGesture~\cite{saleem2026livegesture} streams motion tokens from a causal audio encoder with zero look-ahead, without a privileged teacher.
MIBURI~\cite{mughal2026miburi} and Super Star~\cite{superstar2026} drive autoregressive token generators from spoken-dialogue models, and GestureFAR~\cite{liu2026gesturefar} autoregresses continuous latents with a flow head.
GESTO~\cite{lim2026gesto} distills a bidirectional flow teacher into a one-step chunk-causal student, so each frame can depend on audio up to one chunk ahead.
StreamTalk~\cite{zhang2026streamtalk} streams 2\,s clips with bidirectional speech features, and other systems generate online motion for dyadic conversation~\cite{ng2026sarah}, humanoid robots~\cite{zhang2026proact} or with rolling diffusion~\cite{vu2026rolling}.
No prior work measures the total future information a system uses, from speech representations to rendered motion, or how online models time their motion; our audit and lead/lag metric address both. Beat consistency~\cite{liu2024emage} and perceptual synchrony studies~\cite{kucherenko2024genea} are unsigned, although gesture strokes tend to precede the words they accompany~\cite{mcneill1992hand,terbeek2022timing}.

\noindent\textbf{Distillation from Privileged Teachers:}
Privileged information gives a teacher inputs the student lacks at test time~\cite{vapnik2009lupi,lopezpaz2016unifying,chen2020cheating}.
On-policy training addresses exposure bias in autoregressive models~\cite{bengio2015scheduled,ross2011dagger}, and on-policy distillation trains a student on its own samples toward a teacher's distribution~\cite{agarwal2024gkd}.
Video models distill bidirectional teachers into causal students on self-rollouts~\cite{yin2025causvid,huang2025selfforcing,yin2024dmd}, and guidance can be distilled away~\cite{cideron2025diversity}.
These teachers are larger or slower; ours differs only in hearing future speech. Streaming speech recognition~\cite{kurata2020kd,yu2021dualmode} and translation~\cite{zhang2021futureguided} distill full-context teachers, but not on guided rollouts.
Guidance is usually fixed or scheduled~\cite{wang2024cfgsched} or set from token confidence~\cite{chen2026scalingar,li2025adaptivecfg}; we set it per motion frame.

\section{Look-ahead Evaluation}
\label{sec:lookahead}

\begin{figure}[t]
\centering
\includegraphics[width=\linewidth]{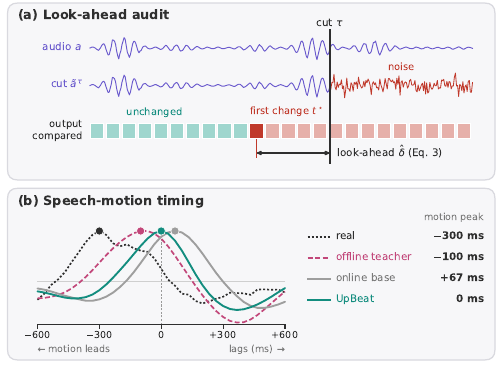}
\caption{Measuring look-ahead and timing. (a) Our look-ahead audit runs a system twice with the same seed, on the audio and on a copy whose audio after a cut $\tau$ is replaced by noise. The first output frame that changes, $t^\star$, gives the look-ahead (\cref{eq:audit}); an online system changes nothing before $\tau$. (b) Cross-correlation between the speaker's loudness and the motion speed on E3D-Online as a function of lag; each curve is scaled to its peak (dots). Real motion and the offline teacher lead the speech, while the online base lags. \ours removes the lag and is in sync (\cref{sec:timing}).}
\label{fig:audit}
\end{figure}

We define online generation and then propose the look-ahead audit, which measures how far a system reaches into the future.

\subsection{Problem Setting}
\label{sec:setting}
Speech audio $a$ arrives as a stream. A motion generator emits SMPL-X~\cite{pavlakos2019smplx} poses $x_{1:T}$ at 30\,fps.
We call a system \emph{online} if the pose for time $t$ is a function of the audio $a_{\le t}$ only, directly or through any intermediate quantity.
An \emph{output delay} $\ell$, waiting for later inputs (motion tokens or audio) before emitting the pose for $t$, is an audio look-ahead of $\ell$. Computation time is display latency, not look-ahead.
Online requires $\delta\le 0$ for its \emph{audio look-ahead}, the furthest audio any output frame depends on:
\begin{equation}
\delta = \sup\,\{\delta' : x_t \text{ depends on } a_{t+\delta'} \text{ for some } t\}.
\label{eq:lookahead}
\end{equation}

\subsection{Look-ahead Audit}
\label{sec:audit}
A model's causal attention mask does not reveal future information that leaks through full-window speech representations, chunk-causal generation or a symmetric motion decoder with two-sided smoothing. We therefore propose the \emph{look-ahead audit}, which estimates $\delta$ end to end by perturbation (\cref{fig:audit}a).
For an audio window $a$ and a cut time $\tau$, let $\tilde a^{\tau}$ equal $a$ up to $\tau$ and noise after it. We recompute the speech representations as the system would, run the system on $a$ and on $\tilde a^{\tau}$ with the same random seed, and find the first output frame that changes,
\begin{equation}
t^\star(a,\tau) = \min\,\{t : x_t(a) \neq x_t(\tilde a^{\tau})\},
\end{equation}
where $x_t(a)$ is output frame $t$ for input $a$.
For a stage with output rate $f$ (15 for tokens), the measured look-ahead is
\begin{equation}
\hat\delta = \max_{a,\,\tau}\,\big(\tau - (t^\star(a,\tau)+1)/f\big),
\label{eq:audit}
\end{equation}
over many windows and cuts $\tau$.
For the output path, we change the motion token of slot $s$ (the span of one token, $\Delta{=}1/15$\,s), whose two poses are shown at $s\Delta$ and $s\Delta{+}\Delta/2$, and find the earliest decoded (and smoothed) frame $t^\star_s$ that moves; the output look-ahead is $\hat\ell=\max_s\,(s\Delta - t^\star_s/f)$ with $f{=}30$ for decoded frames.
We audit each stage separately. A positive $\hat\delta$ or $\hat\ell$ at any stage shows that a system is not online; a non-positive audit is necessary but not sufficient, so for \ours we also bound the look-ahead by construction (\cref{sec:supp_theory}). The audit needs only the ability to run a system, so it also applies to released code (\cref{sec:exp_audit}).

\section{Method}
\label{sec:method}

\begin{figure*}[t]
\centering
\includegraphics[width=\linewidth]{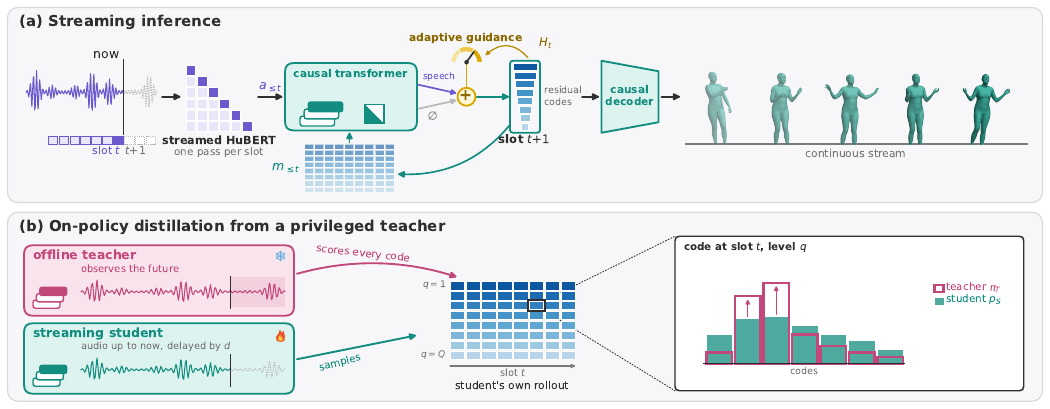}
\caption{Overview of \ours. (a) At inference, each motion slot reads streamed speech representations of the audio heard so far and the motion generated so far; a causal transformer predicts the next slot's residual codes, adaptive guidance mixes the predictions with and without speech ($\varnothing$) with a scale set by the uncertainty $H_t$ of the coarse code, and a causal decoder streams SMPL-X motion. No step reads future audio. (b) In training, the online student samples its own rollout, a frozen offline teacher that observes the future speech scores every code of it, and the student is trained toward the teacher's guided distribution with one exact KL term per motion slot and RVQ level. The student thereby learns what the coming speech implies for its motion while it still sees only past audio.}
\label{fig:overview}
\end{figure*}

\ours (\cref{fig:overview}) generates motion tokens autoregressively from streamed speech and closes the three leaks of \cref{sec:intro} by construction; on-policy privileged distillation and adaptive guidance then recover what the online model loses.

\subsection{Motion Tokenizer}
\label{sec:generator}
A residual-VQ autoencoder~\cite{vandenoord2017vqvae,zeghidour2021soundstream} encodes 30\,fps motion (6D rotations of root, body and hands, root translation; 315 dims) into 15 tokens per second with $Q{=}8$ levels of 1024 codes each. Root heading and position are relative to each window's first frame. It is trained with
\begin{equation}
\mathcal{L}_{\mathrm{tok}} = \sum_{t,c} w_{t,c}\big(|\hat x_{t,c} - x_{t,c}| + (\dot{\hat x}_{t,c} - \dot x_{t,c})^2\big) + \mathcal{L}_{\mathrm{commit}},
\label{eq:tok}
\end{equation}
averaged over frames $t$ and channels $c$, where $\hat x$ is the reconstruction, $\dot x_t = x_t - x_{t-1}$, $w_{t,c}$ weights each body part and each frame by its motion energy, and $\mathcal{L}_{\mathrm{commit}}=\sum_q \|r_q - \mathrm{sg}(e_q)\|^2$ ties the residual $r_q$ at level $q$ to its code $e_q$ ($\mathrm{sg}$: stop-gradient; codebooks use moving averages).

\subsection{Streamed Speech Encoder}
We use layer 12 of HuBERT-large~\cite{hsu2021hubert} (frozen) at 25\,fps. A bidirectional encoder run over a whole window leaks future audio into every frame. We therefore run it per motion slot $j$ on the audio up to the slot's end, $h_j=\mathrm{HuBERT}(a_{\le (j+1)\Delta})$ with $\Delta{=}1/15$\,s, and take each 25\,fps frame from the first slot that uses it.

\subsection{Causal Token Generator}
A 4-layer transformer encodes the streamed representations with a causal mask; a 6-layer decoder, causal over motion frames, cross-attends to audio slots $\le t$, and a small depth head predicts the $Q$ codes of slot $t{+}1$ coarse to fine.
The model has 51.7M trainable parameters and is trained on real motion $y$ (teacher forcing) with the negative log-likelihood
\begin{equation}
\mathcal{L}_{\mathrm{NLL}} = -\sum_{t,q} \log p_\theta(y_{t,q} \mid y_{<t}, y_{t,<q}, a_{\le t}),
\label{eq:nll}
\end{equation}
where $y_{t,q}$ is the code of slot $t$ at level $q$.
A learned null audio memory replaces the audio for 10\% of training windows, enabling classifier-free guidance at generation, $\tilde z = z_\varnothing + g\,(z_a - z_\varnothing)$ on the logits of each level.
The offline teacher is the same model with unmasked audio: it attends to full-window representations, including future speech.

\subsection{Causal Motion Decoder}
The tokenizer's original decoder is symmetric and reaches 5 frames past each token, so we do not use it online. We keep the encoder and codebooks fixed, so the tokens do not change, and replace only the decoder by a causal one: each token produces its own two frames through a $1{\times}1$ convolution, followed by left-padded convolutions, so frames $2k$ and $2k{+}1$ depend only on tokens $\le k$, and the decoder adds no look-ahead.
It is trained to reproduce the original decoder's output on the generator's token windows with \cref{eq:tok} (without $\mathcal{L}_{\mathrm{commit}}$) plus the same weighted squared loss on second differences $\ddot x_t = \dot x_t - \dot x_{t-1}$ against jitter, and rendering uses one-sided (past-only) smoothing.

\noindent\textbf{Continuous Streaming:} We roll a 10.5\,s window forward by 2\,s at a time. For each new window, the motion already emitted inside it is re-expressed in the window's frame, encoded into tokens and forced as the prefix, and only the new 2\,s are generated. The new frames are decoded, placed back in the world frame, and any difference to the last emitted frame is faded out over the new frames only, so nothing already shown changes and streaming adds no look-ahead.

\subsection{On-Policy Privileged Distillation}
\label{sec:distill}
The teacher $p_T(\cdot \mid a)$ has privileged access to the whole window; the student $p_S(\cdot \mid a_{\le t})$ does not.
This is not self-distillation: the teacher is a separate, frozen network that differs from the student only in its input.
Teacher forcing on real motion leaves the student unprepared for its own errors, which are larger because it cannot observe future speech, so we distill on the student's own rollouts.

\noindent\textbf{Guided Rollouts:} The student samples motion $\hat y$ with the deployed sampling temperature and a fixed guidance scale $g$; adaptive guidance (\cref{sec:decoding}) is used only at deployment, after distillation. Half of the rollouts start from scratch and half continue the first second of real motion, so the student learns to start and to continue a stream.

\noindent\textbf{Guided Teacher Target:} The teacher scores every token of $\hat y$ by teacher forcing, with and without audio, and gives the guided target $\pi_T(\cdot \mid \hat y_{<t}, a) = \mathrm{softmax}\big(z_{T,\varnothing} + g_T(z_{T,a} - z_{T,\varnothing})\big)$ per frame and RVQ level.

\noindent\textbf{Objective:} Both models output categorical distributions, so the divergence is exact and needs no critic:
\begin{equation}
\mathcal{L} = \sum_{t}\sum_{q=1}^{Q} \mathrm{KL}\big(\pi_T^{(t,q)} \,\big\|\, p_S^{(t,q)}\big) + \lambda\,\mathcal{L}_{\mathrm{NLL}},
\end{equation}
where $\pi_T^{(t,q)}$ and $p_S^{(t,q)}$ are the teacher's guided and the student's distributions over the code of slot $t$ at level $q$, both given the rollout history $\hat y_{<t}$, and $\mathcal{L}_{\mathrm{NLL}}$ is \cref{eq:nll} on real motion.
We use the forward (mass-covering) KL; the reverse KL shrinks movement (\cref{sec:ablation}).

\noindent\textbf{Predict-Ahead Training:} The student receives its speech representations with a delay $d$ during distillation, while the teacher and targets are unchanged, so it learns to produce motion for speech it has not yet received and removes the remaining lag. At deployment there is no delay.

\subsection{Uncertainty-Adaptive Guidance}
\label{sec:decoding}
A fixed guidance scale trades speech alignment against realism over the whole sequence. We instead set the guidance of slot $t$ from the student's own uncertainty,
\begin{equation}
g_t = g_{\min} + (g_{\max}-g_{\min})\,H_t,
\label{eq:adaptive}
\end{equation}
where $H_t = \mathcal{H}\big(p_S(y_{t,1} \mid y_{<t}, a_{\le t})\big)/\log K$ is the entropy of the student's audio-conditioned distribution over the coarsest code, normalized by $\log K$ ($K$ codes), so $H_t\in[0,1]$ (0: one certain code; 1: uniform), and $g_{\min}$ and $g_{\max}$ are the scales at full confidence and uncertainty.

\section{E3D-Online Benchmark}
\label{sec:benchmark}
Existing co-speech benchmarks are monologues evaluated offline. We build E3D-Online, a benchmark for online conversational motion generation (\cref{tab:bench}).

\noindent\textbf{Dataset:} Embody~3D~\cite{embody3d2025} (CC BY-NC 4.0) contains 500 hours of multi-person conversational SMPL-X motion with a separate audio track per participant. We use all seven categories with audio (acting, AI agent, day life, emotions, icebreakers, location and polyadic conversations) and cut them into 10.5\,s windows: 86k training windows (240\,h) and 531 windows from held-out conversations, of which 480 are evaluated (\cref{sec:supp_data}).

\noindent\textbf{Protocol:} A system is evaluated only on audio it has observed: its look-ahead is audited (\cref{sec:audit}) and reported next to its scores. The model hears only the person's own separated audio track, and held-out windows are split into speaking and listening by the person's voice activity, so the benchmark also covers listening behavior.
Windows are drawn in groups of 60. Group 0 is reserved for development, and results pool the fresh groups 1--7 (420 windows), so they were not used for model selection.
Our models receive only the person's initial facing direction, not any real pose. Forcing the first second to real motion mainly rewards posture: holding that real pose still already scores speech match 0.313 (chance 0.083; \cref{sec:supp_seed}). Among the baselines, EMAGE uses its own 4 real seed frames (133\,ms); Super Star and LoM use none.
We release code, audit protocol, splits, window lists, the evaluation matcher weights and models (CC BY-NC 4.0, as Embody~3D).

\begin{table}[t]
\centering
\small
\resizebox{\columnwidth}{!}{%
\begin{tabular}{lcc}
\toprule
 & BEAT2 protocol~\cite{liu2024emage} & E3D-Online (ours) \\
\midrule
Setting & monologue & multi-person conversation \\
Listening behavior & \xmark & speaking / listening subsets \\
Generation evaluated & offline & online, look-ahead audited \\
Timing metric & BC (unsigned) & signed lead/lag \\
\bottomrule
\end{tabular}}
\caption{The BEAT2 protocol and our E3D-Online, which adds listening, audited look-ahead and signed lead/lag.}
\label{tab:bench}
\end{table}

\noindent\textbf{Metrics:} We report five metrics. \textbf{Speech match} is the retrieval accuracy (top-5 among 60 windows, 3 crops of 3\,s) of a contrastive speech-motion embedding trained on the training set, overall and for speaking and listening windows. \textbf{FD} is the Fr\'echet distance between pose (PCA) and speed features of generated and real motion of the same windows. The \textbf{jerk ratio} is generated over real jerk; it exposes jitter, which FD does not penalize and can even reward. The \textbf{lead/lag} is the signed lag of the peak cross-correlation between the person's loudness and motion speed (negative: motion leads speech). The \textbf{look-ahead} is the audited look-ahead of the whole system (\cref{sec:audit}).
Generation is stochastic, so we average samples per window (\ours and base 6, teacher and ablations 3, baselines 1); confidence intervals use a paired bootstrap over windows, not runs.

\section{Experiments}
\label{sec:experiments}
After the setup, we audit the look-ahead of prior systems, compare \ours with them on BEAT2 and E3D-Online, and report timing, ablations, streaming and a user study.

\subsection{Experimental Setup}
\label{sec:setup}
\noindent\textbf{Datasets:} We use E3D-Online (\cref{sec:benchmark}) and BEAT2~\cite{liu2024emage}, which contains 60\,h of SMPL-X motion with speech from 25 speakers, mostly monologue. Following EMAGE~\cite{liu2024emage}, we use speaker 2 with the standard split (5.5k training windows; 8 validation and 15 test recordings), fine-tune the Embody~3D models on it, and report Fr\'echet gesture distance (FGD) and beat consistency (BC) (official code, mean of 5 samples per recording).

\noindent\textbf{Baselines:} We compare with EMAGE~\cite{liu2024emage} (offline, 2.00\,s audited look-ahead; retrained by us on Embody~3D with two fixes to its released code, \cref{sec:supp_baselines}), LoM~\cite{chen2025lom} (offline, inferred; released model, BEAT2 and zero-shot on Embody~3D), StreamTalk~\cite{zhang2026streamtalk} (2\,s WavLM windows; released model and outputs, BEAT2), Super Star~\cite{superstar2026} (causal, $\ge$6.96\,s look-ahead via audio tokens; trained by us on both datasets), MIBURI~\cite{mughal2026miburi} (causal; released model, BEAT2 and zero-shot on Embody~3D), and our online base (no distillation). LiveGesture, GestureFAR and GESTO have no public code and use other protocols.

\noindent\textbf{Implementation:} The generator uses $d_{\mathrm{model}}{=}512$ and AdamW. The online student is fine-tuned on 48k streamed windows (\cref{sec:supp_arch}). Distillation runs 3000 steps (batch 24, learning rate $3{\times}10^{-5}$, about 3\,h per run on one shared L40S GPU) with sampling temperature 1.3, rollout and teacher guidance $g{=}g_T{=}3.5$, $\lambda{=}0.5$ and a predict-ahead delay $d{=}120$\,ms (3 HuBERT frames). Adaptive guidance uses $[g_{\min},g_{\max}]{=}[2,5]$ on Embody~3D and $[1,2]$ on BEAT2, set on group 0 and the BEAT2 validation recordings. On both datasets, \ours averages the weights of ten distillation runs~\cite{wortsman2022soups} (not selected); other distilled rows use one run. On BEAT2, distillation uses forward KL on plain rollouts for 1500 steps, without guided target or predict-ahead training.

\subsection{Look-ahead Audit Results}
\label{sec:exp_audit}
\begin{table}[t]
\centering
\small
\resizebox{\columnwidth}{!}{%
\begin{tabular}{lcc}
\toprule
Component or system & Look-ahead (s) & Online \\
\midrule
\multicolumn{3}{l}{\emph{Speech representations}} \\
\;HuBERT over the full window, causal mask & $\ge$6.93 & \xmark \\
\rowcolor{upbeatrow}\;HuBERT streamed per slot (\ours) & $-0.067$ & \cmark \\
\multicolumn{3}{l}{\emph{Motion decoder (output path)}} \\
\;Symmetric RVQ decoder & 0.167 & \xmark \\
\;\;+ two-sided smoothing ($\sigma{=}2.5$) & 0.467 & \xmark \\
\rowcolor{upbeatrow}\;Causal decoder (\ours) & 0 & \cmark \\
\multicolumn{3}{l}{\emph{Generation}} \\
\;Chunk-causal, 320\,ms chunks~\cite{lim2026gesto} & up to 0.32$^\dagger$ & \xmark \\
\midrule
\multicolumn{3}{l}{\emph{Full systems}} \\
\;StreamTalk~\cite{zhang2026streamtalk}, 2\,s WavLM windows & up to 1.77 & \xmark \\
\;Super Star~\cite{superstar2026} & $\ge$6.96 & \xmark \\
\;LoM~\cite{chen2025lom} & whole recording$^\ddagger$ & \xmark \\
\;MIBURI~\cite{mughal2026miburi} (audio + transcript) & 0.04 & \xmark \\
\;EMAGE~\cite{liu2024emage} (our training) & 2.00 & \xmark \\
\rowcolor{upbeatrow}\;\ours & $\le 0$ & \cmark \\
\bottomrule
\end{tabular}}
\caption{Look-ahead audit of pipeline stages (top) and full systems (bottom): how long, in seconds, before an audio cut at 3, 5 or 7\,s the output first changes (\cref{eq:audit}). Measured values are lower bounds (\cref{sec:supp_theory}); $\ge$: limited by the window length. Full-window speech representations and symmetric decoders use future input; no part of \ours (green) does. $^\dagger$By construction. $^\ddagger$Inferred from audio tokens that the released code of Super Star and LoM computes with HuBERT k-means over whole recordings.}
\label{tab:audit}
\end{table}

\noindent\textbf{Setup:} We audit each stage of our earlier and final pipelines and the released code of prior systems with \cref{eq:audit}, on held-out windows with cuts at 3, 5 and 7\,s (\cref{tab:audit}).

\noindent\textbf{Results:} Full-window HuBERT representations let the output depend on audio at least 6.93\,s ahead, and the symmetric decoder with two-sided smoothing adds 0.47\,s of output look-ahead. Among full systems, Super Star looks at least 6.96\,s ahead via audio tokens, LoM (inferred) the whole recording and EMAGE 2.00\,s; \ours uses no future audio. Closing the audio leak dropped our near-offline ``online'' model from 0.432 to 0.092 speech match, and retraining on streamed features recovered 0.199 (\cref{sec:supp_leak}).

\noindent\textbf{Discussion:} The leaks do not show in usual metrics, yet closing the audio leak cut speech match almost fivefold.

\subsection{Comparison on BEAT2}
\label{sec:results}
\begin{table}[t]
\centering
\small
\setlength{\tabcolsep}{4pt}
\resizebox{\columnwidth}{!}{%
\begin{tabular}{lcccc}
\toprule
Method (BEAT2, speaker 2) & Look-ahead & FGD $\downarrow$ & BC & Jerk \\
\midrule
Real motion & -- & 0 & 0.744 & 1.00 \\
EMAGE~\cite{liu2024emage} & offline & 0.615 & 0.591 & 1.04 \\
LoM~\cite{chen2025lom} & offline$^\ddagger$ & 0.517 & 0.671 & 1.74 \\
StreamTalk~\cite{zhang2026streamtalk} (released) & 1.77\,s & 0.379 & 0.742 & 1.31 \\
\;future audio removed, not retrained & 0 & 0.895 & 0.775 & 122.5 \\
Super Star~\cite{superstar2026} (our training) & $\ge$6.96\,s & 3.154 & 0.477 & 1.60 \\
MIBURI~\cite{mughal2026miburi} (released)$^*$ & 0.04\,s & 4.213 & 0.779 & 1.18 \\
\ours teacher (offline) & offline & 0.585 & 0.768 & 0.93 \\
\midrule
\ours, 67\,ms output delay & 67\,ms & 0.609 & 0.786 & 3.10 \\
\ours, 133\,ms output delay & 133\,ms & 0.608 & 0.787 & 2.55 \\
\rowcolor{upbeatrow}\ours & 0\,s & 0.728 & 0.783 & 3.90 \\
\bottomrule
\end{tabular}}
\caption{Comparison on the BEAT2 test set (speaker 2), 5 samples per recording, no real starting poses (EMAGE: its 4 official seed frames). With zero look-ahead, \ours beats StreamTalk with its future audio silenced (not retrained; this also makes it jitter heavily), and its beat consistency (BC) is closer to real motion than that of the offline EMAGE and LoM. When its decoder waits for one or two later motion tokens (output delay), its FGD reaches that of EMAGE. Jerk: generated over real (1 is ideal). $^\ddagger$Offline; inferred from its audio tokens (\cref{tab:audit}). $^*$Released 4-speaker checkpoint.}
\label{tab:beat2}
\end{table}

\noindent\textbf{Setup:} On this monologue benchmark (\cref{tab:beat2}), we compare with offline methods, with MIBURI and Super Star, and with StreamTalk without its future audio (not retrained).

\noindent\textbf{Results:} \ours with zero look-ahead reaches FGD 0.728, ahead of StreamTalk without future audio (0.895), and its beat consistency (0.783) is closer to that of real motion (0.744) than that of EMAGE (0.591) and LoM (0.671). EMAGE (0.615), LoM (0.517) and StreamTalk (0.379) reach lower FGD, but observe much more of the future: the whole clip, the whole recording (inferred) and 1.77\,s. With a decoder that waits for one or two later motion tokens (67 or 133\,ms), the FGD of \ours drops to 0.609 and 0.608. Without distillation, the online base reaches FGD 0.710 and the same BC (\cref{sec:supp_beat2}).

\noindent\textbf{Discussion:} Without its future audio, the FGD of StreamTalk rises from 0.379 to 0.895, while \ours is trained for zero look-ahead. A one-token output delay brings the FGD of \ours to that of EMAGE (0.609 vs.\ 0.615), so the zero-look-ahead decoder accounts for most of the remaining gap to EMAGE.

\begin{table}[t]
\centering
\small
\setlength{\tabcolsep}{3.5pt}
\resizebox{\columnwidth}{!}{%
\begin{tabular}{lccccc}
\toprule
Method (E3D-Online) & \shortstack{Look-ahead\\(audio / out)} & Speech $\uparrow$ & FD $\downarrow$ & Jerk & Lag (ms) \\
\midrule
Real motion & -- & 0.599 & 0 & 1.00 & $-300$ \\
Audio NN retrieval (window) & window / -- & 0.299 & 2.29 & 0.86 & none \\
\;online (re-retrieved every 1\,s) & 0 / -- & 0.231 & 1.55 & 5.63 & none \\
\midrule
EMAGE~\cite{liu2024emage} (4 seed frames) & 2.00\,s / -- & 0.166 & 6.05 & 1.19 & none \\
Super Star~\cite{superstar2026} & $\ge$6.96\,s / -- & 0.127 & 17.05 & 5.71 & none \\
MIBURI~\cite{mughal2026miburi}$^*$ & 0.04\,s / -- & 0.080 & 14.58 & 1.26 & $+333$ \\
LoM~\cite{chen2025lom}$^*$ & offline$^\ddagger$ / -- & 0.119 & 9.03 & 2.83 & none \\
\ours teacher (offline) & offline & 0.556 & 4.28 & 0.47 & $-100$ \\
\midrule
\rowcolor{upbeatrow}\ours & 0 / 0 & \textbf{0.332} & 4.51 & 2.59 & $0$ \\
\bottomrule
\end{tabular}}
\caption{Comparison on E3D-Online (420 held-out windows, no real starting pose except where marked). With zero look-ahead and lag, \ours (causal decoder, 6 samples per window; teacher 3, baselines 1) doubles the speech match of the best generative baseline. Offline rows use their own decoders. Lag: delay of the motion peak after the loudness peak ($<0$: motion leads). Audio NN retrieval plays the training clip with the closest speech representations, over the whole window or re-run every 1\,s on past audio, with a 6-frame cross-fade (online). $^\ddagger$Inferred from its audio tokens. $^*$Zero-shot; MIBURI uses its own transcripts (403 windows). Super Star and LoM: 366 windows. Jerk: generated over real (1 is ideal). Bold: best online.}
\label{tab:embody}
\end{table}

\subsection{Comparison on E3D-Online}
\label{sec:results_e3d}
\noindent\textbf{Setup:} We compare with the baselines, our online base and audio nearest-neighbor retrieval of training clips, over the whole window or online (\cref{tab:embody}; online base in \cref{tab:ablation}).

\noindent\textbf{Results:} \ours reaches speech match 0.332 with zero look-ahead and zero lag, twice the best generative baseline (EMAGE, 0.166). It is on par with whole-window retrieval of real clips (0.299; paired 95\% CI of the difference $[-0.005, +0.071]$) and above online retrieval (0.231; $[+0.071, +0.130]$). Over the online base, it gains $+0.133$ ($[+0.115, +0.150]$), lowers jerk (2.59 vs.\ 2.70) and removes the 67\,ms lag; its FD is higher (4.51 vs.\ 3.52). It improves on the base while speaking (0.379 vs.\ 0.243) and listening (0.285 vs.\ 0.155), and beats whole-window retrieval while speaking ($[+0.049, +0.159]$). A second matcher (another seed, not used for model choice) gives the same ranking (\ours 0.326, base 0.204, EMAGE 0.144).

\noindent\textbf{Discussion:} The gain over the base comes from distillation (\cref{sec:ablation}), which transfers what the coming speech implies for the motion. EMAGE holds similar poses across a window (\cref{fig:qual}); online retrieval loses by switching clips.

\subsection{Speech-Motion Timing}
\label{sec:timing}
\noindent\textbf{Setup:} We measure the lead/lag on E3D-Online, with bootstrap 95\% CIs (\cref{fig:audit}b).

\noindent\textbf{Results:} Real motion leads the speech by 300\,ms ($[-367, -33]$), and the offline teacher, with its own future-seeing decoder, by 100\,ms ($[-100,-67]$; $+33$\,ms through our causal decoder, \cref{tab:supp_lag}). Our zero-look-ahead base lags by $+67$\,ms ($[+67,+67]$), of which one frame comes from the one-sided smoothing. Distillation moves the peak to $+33$\,ms, predict-ahead training to 0\,ms ($[0,0]$).

\noindent\textbf{Discussion:} Without future speech, the base reacts to the speech; \ours removes this lag and is in sync, but does not yet lead like real motion.

\subsection{Ablation Study}
\label{sec:ablation}
\begin{table}[t]
\centering
\small
\setlength{\tabcolsep}{4pt}
\resizebox{\columnwidth}{!}{%
\begin{tabular}{lcccc}
\toprule
Variant (E3D-Online, groups 1--7) & Speech $\uparrow$ & FD $\downarrow$ & Jerk & Lag (ms) \\
\midrule
Online base & 0.199 & 3.52 & 2.70 & $+67$ \\
+ forward-KL on-policy distillation & 0.215 & 3.96 & 2.36 & $+67$ \\
+ guided rollouts & 0.252 & 4.17 & 2.41 & $+100$ \\
+ guided teacher target & \textbf{0.380} & 4.54 & 2.70 & $+33$ \\
+ predict-ahead training (120\,ms) & 0.358 & 4.65 & 2.82 & $\mathbf{0}$ \\
+ 10-run weight average & 0.372 & 4.62 & 2.77 & $\mathbf{0}$ \\
\midrule
Guided target + RVQ-level weights & 0.376 & 4.66 & 2.91 & -- \\
Guided target, off-policy (teacher-forced) & 0.301 & 3.91 & 3.41 & $+33$ \\
Reverse KL instead of forward$^\dagger$ & 0.211 & 4.42 & 2.12 & -- \\
\midrule
Weight average + adaptive guidance (\ours) & 0.332 & 4.51 & 2.59 & $\mathbf{0}$ \\
\bottomrule
\end{tabular}}
\caption{Ablation of \ours on E3D-Online (420 held-out windows). Top: from the online base without distillation, each row adds one component. Middle: variants we did not keep. Last row: \ours, the weight average with adaptive guidance. One training run per row, $g{=}3.5$, 3 samples per window (base, weight average and \ours: 6; the last two average ten runs). The guided target gives the largest gain; predict-ahead training removes the lag. Bold: best speech and lag. $^\dagger$Instead of forward KL.}
\label{tab:ablation}
\end{table}

\noindent\textbf{Setup:} We add the components of \ours one at a time on fresh groups and test each step with a paired bootstrap (\cref{tab:ablation}). To isolate the future speech, we replace the privileged teacher by the online base, i.e., on-policy self-distillation (three training runs each; \cref{tab:supp_nofuture}). The last row replaces $g{=}3.5$ by adaptive guidance.

\noindent\textbf{Results:} The largest significant gains come from guided rollouts ($+0.037$, $[+0.015, +0.058]$) and the guided teacher target ($+0.128$, $[+0.103, +0.152]$); forward-KL distillation alone adds $+0.016$ (n.s.). Predict-ahead training costs 0.022 speech match ($[-0.043, -0.001]$) to remove the remaining 33\,ms lag, and averaging the weights of ten runs~\cite{wortsman2022soups} adds $+0.027$ ($[+0.007, +0.048]$; 3 samples per window). RVQ-level weights are n.s.; the reverse KL keeps speech match but shrinks movement (mean speed 0.76 of real vs.\ 0.92 for forward KL). Off-policy distillation loses 0.078 ($[-0.100, -0.057]$) with the guided target and gives no gain with the plain forward KL (\cref{tab:supp_neg}).
Self-distillation raises speech match only from 0.199 to 0.276, against 0.371 with the privileged teacher ($[+0.079, +0.110]$).
Adaptive guidance lowers jerk from 2.77 to 2.59 and FD from 4.62 to 4.51 at a cost of 0.041 speech match ($[-0.056, -0.025]$). At equal speech match, it has lower jerk than fixed $g{=}2.75$ (2.59 vs.\ 2.69; median difference $-0.12$, $[-0.21, -0.04]$).

\noindent\textbf{Discussion:} The teacher's signal helps most on the student's own guided rollouts; off-policy, it helps less with the guided target and not at all with the plain forward KL. The future speech accounts for about half of the gain (0.095 of 0.172), and the rest comes from guided on-policy training. Adaptive guidance trades speech match for smoother motion; at equal speech match it is smoother than fixed $g{=}2.75$ and comparable to $g{=}2.5$ and $3.0$ (\cref{tab:supp_guid}).

\subsection{Streaming and Runtime}
\label{sec:exp_stream}
\noindent\textbf{Setup:} We stream 60\,s of 20 held-out tracks and measure the \emph{seam jump}, the pose change across a window boundary over the typical change between frames, and the time per slot on one L40S GPU.

\noindent\textbf{Results:} The seam jump is 0.88 for \ours, against 21.8 when each window is generated independently, and FD per 10\,s segment shows no trend. Each 66.7\,ms slot takes about 17\,ms (9.3\,ms for HuBERT; real-time factor 0.25).

\noindent\textbf{Discussion:} Prefix forcing keeps window boundaries smooth, and \ours runs in real time.

\subsection{User Study}
\label{sec:userstudy}
\begin{figure}[t]
\centering
\includegraphics[width=\linewidth]{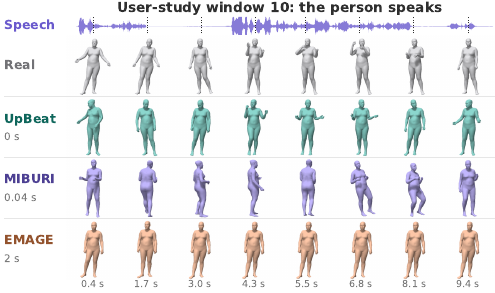}
\caption{A user-study window of E3D-Online where the person speaks, with the first sample of every system; labels give each system's look-ahead. \ours varies its arm and hand gestures with the speech, as the real person does, while EMAGE holds nearly the same pose although it observes 2\,s of future speech. The 16 windows are described in \cref{sec:supp_study}.}
\label{fig:qual}
\vspace{0.6em}
\centering
\small
\makeatletter\def\@captype{table}\makeatother
\begin{tabular}{lcc}
\toprule
\ours preferred over & Fit to speech & Naturalness \\
\midrule
EMAGE (offline) & 92.7\%$^{\ast\ast}$ & 93.3\%$^{\ast\ast}$ \\
MIBURI & 70.0\%$^{\ast}$ & 62.0\% \\
Real motion & 42.0\% & 36.0\%$^{\ast}$ \\
\bottomrule
\end{tabular}
\caption{User study: share of the 450 judgments per question (15 raters, 16 windows) that prefer \ours. Sign test: $^{\ast}p{<}0.05$, $^{\ast\ast}p{<}0.001$.}
\label{tab:userstudy}
\end{figure}

\noindent\textbf{Setup:} We compare \ours with the offline EMAGE (2\,s look-ahead), the streaming MIBURI and real motion on 16 windows, 8 with the person speaking and 8 listening (one in \cref{fig:qual}). A posture rule fixed before any rating keeps windows where every system stays standing (\cref{sec:supp_study}). Each pair shows two 10\,s clips side by side with the conversation audio, in random order and sides, and every system uses its first sample. Fifteen volunteers each judged 30 pairs (450 answers per question), answering ``Which motion fits the speech better?'' and ``Which looks more natural?''.

\noindent\textbf{Results:} Raters prefer \ours over EMAGE on both questions in all 16 windows (\cref{tab:userstudy}). Against MIBURI, they prefer \ours for fit in 10 of 12 windows, and less clearly for naturalness (62.0\%, $p{=}0.092$). They prefer real motion in most windows, most clearly for naturalness ($p{=}0.013$). The preferences hold while the person speaks and listens (fit vs.\ EMAGE 90.7 / 94.7\%, vs.\ MIBURI 74.7 / 65.3\%).

\noindent\textbf{Discussion:} Both comparisons agree in direction with speech match: raters prefer \ours to EMAGE although EMAGE observes 2\,s of future speech. The remaining gap to real motion is largest for naturalness.

\section{Conclusion}
\label{sec:conclusion}
We introduced \ours, a zero-look-ahead streaming co-speech motion model, a look-ahead audit that exposes hidden future use, and an online conversational benchmark.
The audit finds at least 6.9\,s of hidden look-ahead in common pipelines, and the signed lead/lag metric shows that an online model without it lags the speech.
Distilling a teacher with privileged access to future speech on the student's own rollouts recovers part of what an online model loses, and predict-ahead training brings its motion into sync.

\section{Limitations}
\label{sec:limitations}
Our speech-match metric is a contrastive embedding trained on Embody~3D, so we also report FD, jerk, timing, BEAT2 and a user study.
Retrieval has lower FD; whole-window retrieval also has lower jerk and higher speech match while listening.
\ours is in sync with the speech but does not yet lead it; closing that gap by anticipation, not look-ahead, is the open problem our benchmark measures. Guidance can couple speed to loudness more than people do (\cref{fig:supp_coupling}). The causal decoder adds jitter, faces and fingers are not evaluated separately, and partner motion is unused.

\section*{LLM Usage Statement}
We used Claude (Anthropic) as an assistant for drafting and editing text, grammar, figure plotting scripts, and experiment code. The authors conceived the research, designed the method and experiments, and directed all work, and they verified and manually checked all text, figures, code and results.

{
    \small
    \bibliographystyle{ieeenat_fullname}
    \bibliography{main}
}

\twocolumn[{\centering\Large\bfseries Appendix\par\vspace{1.2em}}]
\appendix
\setcounter{section}{0}\setcounter{table}{0}\setcounter{figure}{0}\setcounter{equation}{0}
\renewcommand{\thesection}{S\arabic{section}}
\renewcommand{\thetable}{S\arabic{table}}
\renewcommand{\thefigure}{S\arabic{figure}}
\renewcommand{\theequation}{S\arabic{equation}}
\renewcommand{\theHsection}{S\arabic{section}}
\renewcommand{\theHtable}{S\arabic{table}}
\renewcommand{\theHfigure}{S\arabic{figure}}
\renewcommand{\theHequation}{S\arabic{equation}}
\renewcommand{\topfraction}{0.9}
\renewcommand{\bottomfraction}{0.8}
\renewcommand{\textfraction}{0.07}
\renewcommand{\floatpagefraction}{0.85}
\renewcommand{\dbltopfraction}{0.9}
\renewcommand{\dblfloatpagefraction}{0.85}
\setcounter{topnumber}{3}
\setcounter{bottomnumber}{2}
\setcounter{totalnumber}{5}
\widowpenalty=10000
\clubpenalty=10000
\displaywidowpenalty=10000
\brokenpenalty=10000
\section{Resources and Materials}
\label{sec:supp_videos}
\noindent\textbf{Overview:} This appendix details the look-ahead audit (\cref{sec:supp_lookahead}), the E3D-Online benchmark (\cref{sec:supp_bench}) and the user study (\cref{sec:supp_study}), adds results to every experiment of the main paper (\cref{sec:supp_results}), and records our design history (\cref{sec:supp_history}) and implementation (\cref{sec:supp_impl}).

{\raggedright
\noindent\textbf{Videos:} \href{https://mubtasimahasan.github.io/UpBeat/}{\texttt{mubtasimahasan.github.io/UpBeat}}, the project page.

\noindent\textbf{Code:} \href{https://github.com/mubtasimahasan/UpBeat}{\texttt{github.com/mubtasimahasan/UpBeat}}, with the E3D-Online benchmark (\cref{sec:supp_bench}), the look-ahead audit (\cref{sec:supp_audit}) and the code of \ours.

\noindent\textbf{Weights:} \href{https://huggingface.co/mubtasim/UpBeat}{\texttt{huggingface.co/mubtasim/UpBeat}}, the trained models.\par}

\section{Look-ahead Evaluation Method}
\label{sec:supp_lookahead}
This section details how we run the look-ahead audit of main paper Sec.~3.2. We audit the audio path (speech representations to token logits) and the output path (tokens to poses) separately, then the whole deployed system and the prior systems. We then state what the audit can and cannot prove (\cref{sec:supp_theory}).

\subsection{Audio Path}
\label{sec:supp_audit}
The generator predicts one motion slot every $\Delta{=}1/15$\,s (15 tokens per second), so slot $j$ starts at $j/15$\,s. For each window and each cut time $\tau\in\{3,5,7\}$\,s, we replace the audio after $\tau$ by Gaussian noise with the window's standard deviation and recompute the speech representations exactly as the system does. We then run the generator on the original and on the perturbed audio. In both runs it is teacher-forced: its motion history is the window's real motion tokens, not its own samples. With the same history, any change in the logits can only come from the perturbed audio, so the test is deterministic.
We find the first position $t$ whose logits change (maximum absolute change above $10^{-3}$). These logits predict slot $t{+}1$, whose first pose is shown at $(t{+}1)/15$\,s, so the look-ahead is $\tau-(t{+}1)/15$ (main paper Eq.~(3) with $f{=}15$), maximized over windows and cuts. A value of $-0.067$\,s (one slot) means that the logits of every slot depend only on audio before the slot starts.

We probed four kinds of models. (i) The near-offline model, on 24 windows. It is an earlier version of our online model: the same generator with a causal audio mask, but trained and run on full-window representations. It is neither the final \ours nor the offline teacher, which has no audio mask. In every window and at every cut, its first logit already changes, so its look-ahead is $\tau-0.067$\,s, or 6.93\,s at $\tau{=}7$\,s; the window start limits this value, so the true look-ahead is at least 6.93\,s. (ii) The final \ours with streamed representations, on 24 windows: $-0.067$\,s at every cut. (iii) The other streamed models (the online base and the ablation variants). They use the same streamed representations and causal mask as (ii), so we probed them only as a spot check on 5 windows each; all were negative. (iv) The audio tokens of Super Star and LoM (below).

\subsection{Output Path}
\begin{figure}[tb]
\centering
\includegraphics[width=\linewidth]{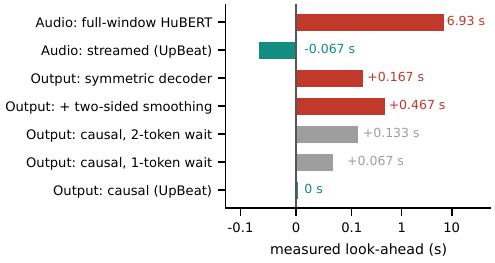}
\caption{Look-ahead audit of each pipeline stage (seconds, maximum over windows and cuts; symmetric-log axis). On the audio path, full-window HuBERT representations let the output depend on audio 6.93\,s ahead, while the streamed representations of \ours give $-0.067$\,s, so no slot depends on audio after it starts. On the output path, the symmetric decoder and two-sided smoothing reach later motion tokens, causal decoders that wait for 1 or 2 later tokens add 67 or 133\,ms, and the causal decoder of \ours adds none.}
\label{fig:supp_stage}
\end{figure}

We change one motion token at slot $s$, decode (and smooth), and find the earliest output frame that moves. The symmetric decoder reaches 0.167\,s ahead and 0.467\,s with two-sided smoothing ($\sigma{=}2.5$); the causal decoders reach 0, 0.067 and 0.133\,s, the number of later tokens they wait for. \Cref{fig:supp_stage} summarizes both paths.

\subsection{Whole Deployed System}
Teacher forcing tests the generator alone. We also probed the deployed \ours, the final model exactly as it runs live: it samples its own tokens with adaptive guidance, and the causal decoder and one-sided smoothing turn them into poses. We use the same random seed for both runs (seeded and unseeded starts, 24 windows, every cut). No pose before the cut changes, so the whole system has a look-ahead of $-0.067$\,s.

\subsection{Prior Systems}
We probe the released code of prior systems in the same way (\cref{tab:supp_audit_cuts}). EMAGE (our Embody~3D training) was probed like our models. StreamTalk was probed on all 15 BEAT2 test recordings; its value at each cut depends on where the cut falls in its 2\,s WavLM window, so we report up to 1.77\,s. MIBURI was probed with both its audio and its transcript cut. The chunk-causal row of main paper Tab.~2 holds by construction.

\noindent\textbf{Super Star and LoM Audio Tokens:} The released training and evaluation code of Super Star computes HuBERT-base k-means audio tokens (50 tokens per second) over whole recordings, in chunks of up to 100\,s, before its causal generator reads them. LoM reads the same tokens, so we infer its look-ahead from them. Perturbing the audio after $\tau$ changes tokens back to the start of the window. We apply main paper Eq.~(3) with $f{=}50$ audio tokens per second to 24 windows and cuts at 3, 5 and 7\,s. Noise after the cut changes tokens up to 6.98\,s earlier at $\tau{=}7$\,s, and at least 6.68\,s earlier in every window. Super Star's audio input therefore looks at least 6.96\,s ahead, as reported in the main paper.

The measured value cannot exceed $\tau-1/f$ (6.98\,s at $\tau{=}7$\,s), since no token before the window start exists to change. The tokens depend on the whole chunk, so the true look-ahead can reach the chunk length.
\begin{table}[tb]
\centering
\small
\setlength{\tabcolsep}{3pt}
\resizebox{\columnwidth}{!}{%
\begin{tabular}{lccc}
\toprule
System (audio path) & $\tau{=}3$\,s & $\tau{=}5$\,s & $\tau{=}7$\,s \\
\midrule
\ours, streamed representations & $-0.067$ & $-0.067$ & $-0.067$ \\
Near-offline model, full-window & 2.93 & 4.93 & 6.93 \\
EMAGE (2\,s future audio) & 2.00 & 1.97 & 2.00 \\
StreamTalk (2\,s WavLM windows) & 1.233 & 1.500 & 1.767 \\
Super Star / LoM audio tokens & 2.98 & 4.98 & 6.98 \\
\bottomrule
\end{tabular}}
\caption{Audited audio look-ahead (s) at each cut $\tau$, maximum over windows (\ours and the near-offline model: 24 windows; StreamTalk: 15 BEAT2 recordings; Super Star tokens: 24 windows, Eq.~(3) with $f{=}50$). Values close to $\tau$ mean the output changes from the window start, so the cut only bounds them from below. \ours alone stays negative at every cut.}
\label{tab:supp_audit_cuts}
\end{table}

\subsection{What the Audit Guarantees}
\label{sec:supp_theory}
The audit runs a system on finitely many windows. Its values never overstate the look-ahead: each one is a lower bound (Lemma S.1). A clean audit alone, however, cannot prove that a system is online, so for \ours we prove an upper bound from the architecture (Theorem S.3). Together, the two bracket the look-ahead of \ours.

\noindent\textbf{Definitions:} Time is divided into motion slots of length $\Delta{=}1/15$\,s. Slot $k$ starts at
\begin{equation}
s_k=k\Delta
\end{equation}
and shows two poses, at $s_k$ and $s_k{+}\Delta/2$. We write $a|_s$ for the audio on $[0,s]$. A system $F$ takes audio $a$ and a random seed $\xi$ and returns the poses $F_k(a,\xi)$ of every slot $k$.

$F$ has look-ahead at most $\ell$ if two audio inputs that agree up to time $s_k{+}\ell$ always give slot $k$ the same poses. That is, for every slot $k$,
\begin{equation}
a|_{s_k+\ell}=a'|_{s_k+\ell}\ \Rightarrow\ F_k(a,\xi)=F_k(a',\xi).
\label{eq:supp_la}
\end{equation}
The look-ahead $\delta(F)$ (main paper Eq.~(1)) is the smallest such $\ell$. $F$ is online if $\delta(F)\le 0$, that is, if no slot depends on audio after the slot starts.

\noindent\textbf{Lemma S.1 (The Audit Never Overstates Look-ahead):} Let $\tilde a^{\tau}$ be $a$ with the audio after $\tau$ replaced by noise. If slot $k$ changes, $F_k(a,\xi)\neq F_k(\tilde a^{\tau},\xi)$, then
\begin{equation}
\delta(F)\ \ge\ \tau-s_k.
\end{equation}
Hence the audited value is a lower bound: $\hat\delta\le\delta(F)$.

\noindent\emph{Proof.} The inputs $a$ and $\tilde a^{\tau}$ agree on $[0,\tau)$. Take any $\ell<\tau-s_k$. Then $s_k{+}\ell<\tau$, so the two inputs agree up to $s_k{+}\ell$, and \cref{eq:supp_la} would force slot $k$ to be equal in both runs. It is not, so no $\ell<\tau-s_k$ bounds the look-ahead, and $\delta(F)\ge\tau-s_k$. Maximizing over windows and cuts gives $\hat\delta\le\delta(F)$.\hfill$\square$

A positive audited value therefore proves that a system uses future audio. The converse does not hold: a system can depend on future audio in a way that the tested windows never trigger. The audited values of other systems (main paper Tab.~2) are therefore lower bounds: their true look-ahead can only be larger. For \ours, we do not rely on the audit alone. Theorem S.3 below proves from the architecture that its look-ahead is at most 0, and the audit measures $-0.067$\,s, so \ours is online.

\noindent\textbf{Lemma S.2 (Teacher Forcing Suffices):} Let a generator sample one slot at a time,
\begin{equation}
y_k=\sigma\big(z_k(a,y_{<k}),\,\xi_k\big),
\end{equation}
where $z_k$ are the logits of slot $k$ given audio $a$ and the history $y_{<k}$, and $\sigma$ is a fixed sampling rule, guidance included. Suppose that for every history $h$, the logits $z_k(a,h)$ depend on $a$ only through $a|_{s_k+\ell}$. Then every sampled token $y_k$ also depends on $a$ only through $a|_{s_k+\ell}$, given the seed $\xi$.

\noindent\emph{Proof.} By induction on $k$. Each earlier token $y_j$, $j<k$, depends only on $a|_{s_j+\ell}$, which is part of $a|_{s_k+\ell}$. So the history $y_{<k}$, the logits $z_k(a,y_{<k})$ and the token $y_k$ depend only on $a|_{s_k+\ell}$.\hfill$\square$

The audit checks the hypothesis of Lemma S.2 with the real-motion history, which removes sampling noise from the test. That the hypothesis holds for every history follows from the causal mask. Sampled rollouts, which the deployed system produces, therefore inherit the bound.

\noindent\textbf{Theorem S.3 (Look-ahead of a Pipeline):} Consider a pipeline that meets three conditions:

\noindent\hspace{1em}(i) The speech representations read for slot $k$ depend only on $a|_{s_k+\ell_a}$.

\noindent\hspace{1em}(ii) The generator's logits $z_k$ read only these representations and the earlier tokens $y_{<k}$.

\noindent\hspace{1em}(iii) The decoded poses of slot $k$ depend only on the tokens $y_{\le k+L}$.

\noindent Then
\begin{equation}
\delta(F)\ \le\ \ell_a+L\Delta.
\label{eq:supp_bound}
\end{equation}

\noindent\emph{Proof.} By (i) and (ii), the logits of slot $k$ depend only on $a|_{s_k+\ell_a}$ for every history, so by Lemma S.2 each token $y_k$ depends only on $a|_{s_k+\ell_a}$. By (iii), the poses of slot $k$ depend only on the tokens up to $k{+}L$, hence only on $a|_{s_{k+L}+\ell_a}=a|_{s_k+L\Delta+\ell_a}$. In continuous streaming, the prefix of each new window and the seam fade use only poses already emitted, which satisfy the same bound.\hfill$\square$

\noindent\textbf{Applying the Theorem:} \Cref{tab:supp_bound} applies the theorem. For \ours, $\ell_a{=}0$: slot $k$ reads representations $h_j$, $j<k$, each computed on audio up to $(j{+}1)\Delta\le s_k$ and never recomputed (\cref{sec:supp_impl}). The causal mask gives (ii), and adaptive guidance uses only $z_k$. The causal decoder with one-sided smoothing gives $L{=}0$. Hence $-0.067\le\delta\le 0$\,s. A decoder that waits for $L$ later tokens adds $L\Delta$, the output delay of main paper Sec.~3.1.
\begin{table}[tb]
\centering
\small
\setlength{\tabcolsep}{3pt}
\resizebox{\columnwidth}{!}{%
\begin{tabular}{lccc}
\toprule
Pipeline & $\ell_a$ & $L$ & Look-ahead (audit / bound) \\
\midrule
\ours (streamed, causal decoder) & 0 & 0 & $-0.067$ / $\le 0$\,s \\
Causal decoder waiting 1 or 2 tokens & 0 & 1 or 2 & 0.067 or 0.133 / $\le L\Delta$ \\
Full-window HuBERT & window & -- & $\ge$6.93\,s / -- \\
Super Star and LoM tokens & chunk ($\le$100\,s) & -- & $\ge$6.96\,s / -- \\
\bottomrule
\end{tabular}}
\caption{Theorem S.3 applied to each pipeline: audio look-ahead $\ell_a$ of the speech representations, number $L$ of later tokens the decoder waits for, and the audited look-ahead against the bound $\ell_a+L\Delta$. For \ours, the audit and the bound bracket the look-ahead in $[-0.067, 0]$\,s; where (i) fails, the bound is the window or chunk length and the audit gives only a lower bound.}
\label{tab:supp_bound}
\end{table}

\section{E3D-Online Benchmark Details}
\label{sec:supp_bench}
This section describes the data and splits of E3D-Online (\cref{sec:supp_data}), its metrics and tests (\cref{sec:supp_metrics}), how we trained and ran the baselines (\cref{sec:supp_baselines}), and why we evaluate without a real-motion seed (\cref{sec:supp_seed}).

\subsection{Data and Splits}
\label{sec:supp_data}
\begin{figure}[tb]
\centering
\includegraphics[width=\linewidth]{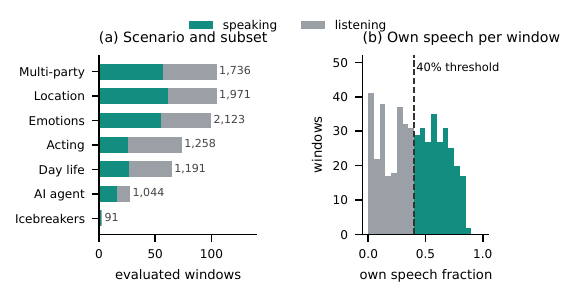}
\caption{Composition of the 480 evaluated E3D-Online windows (groups 0--7). (a) Windows per Embody~3D scenario, split into speaking (own speech in at least 40\% of the window) and listening; numbers give the training recordings per scenario. (b) Own-speech fraction per window, with the 40\% threshold. The two subsets are about equally large (244 speaking, 236 listening), and every scenario contributes to both, so neither subset rests on a single scenario.}
\label{fig:supp_bench_stats}
\end{figure}

\begin{figure}[tb]
\centering
\includegraphics[width=\linewidth]{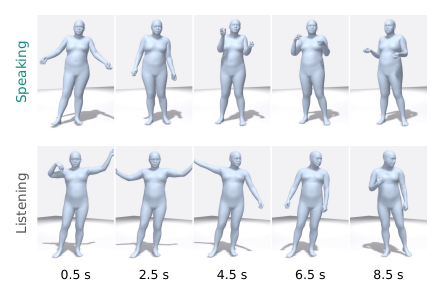}
\caption{Real motion in a speaking (window 10) and a listening (window 134) E3D-Online window, every 2\,s; both are user-study windows. Listeners also move, here with large arm gestures, so the listening subset tests more than standing still.}
\label{fig:supp_bench_frames}
\end{figure}

\noindent\textbf{Dataset:} Embody~3D windows are 10.5\,s long: 150 motion slots at 15 tokens per second, plus 8 slots of model context. Training uses 46,085 windows selected by a loudness gate (each recording's windows at or above its median loudness, 128\,h) and 40,144 windows the gate left out (111.5\,h). \Cref{fig:supp_bench_stats} shows how the evaluated windows spread over the Embody~3D scenarios and the two subsets, and \cref{fig:supp_bench_frames} shows real motion from each subset. BEAT2 uses speaker 2 with the standard split.

\noindent\textbf{Splits:} The evaluation windows come from held-out conversations, so no evaluation recording is used in training. Some of their speakers also appear in other training conversations, as in BEAT2, whose standard split trains and tests on the same speaker. We test whether this matters: with 60 evaluation speakers removed from all training, \ours scores the same on their windows as the model trained on them (0.310 vs.\ 0.310; \cref{tab:supp_spk}).
Evaluation uses groups of 60 held-out windows. Group 0 was used to choose recipes and is reported only for ablations; groups 1--7 (420 windows) are fresh and pooled for the main results. The held-out set has 531 windows, of which these groups use 480; the other 51 are never evaluated.

\noindent\textbf{Partner Audio:} The model hears only the person's own separated track. In listening windows, this track is at $-73.2$\,dB, 15.2\,dB below the loudest partner, and its envelope is negatively correlated with the partner's ($-0.33$; shuffled partner $+0.02$; 531 windows), so partner bleed does not drive listening motion. Adding the partner's audio as input gave no gain (listening 0.533 vs.\ 0.582 without it; group 0, old decoder).

\noindent\textbf{Licenses and Ethics:} We use Embody~3D (CC BY-NC 4.0), BEAT2 (Apache 2.0, as listed on its dataset page) and the SMPL-X model (non-commercial research license). Embody~3D contains the voices and motion of real people; we do not identify participants, and we release models only for non-commercial research, since person-specific avatars driven by live speech could be misused for impersonation.

\subsection{Metrics}
\label{sec:supp_metrics}
\noindent\textbf{Speech Match:} A contrastive speech-motion embedding is trained on the training set. For each window we take 3 crops of 3\,s and report top-5 retrieval accuracy of the generated motion against the audio of all 60 windows of the group (chance 0.083). The crops start at 1.5, 4.25 and 7.0\,s. By default, group scores are averaged over the groups; this equals the window-weighted average (the mean over windows) when every group has 60 windows. Window sets: 420 (all systems), 366 (windows for which Super Star and LoM produce output) and 403 (MIBURI); with unequal groups we say which average we use. Speaking windows are those where the person's own separated track is active at least 40\% of the time; the rest are listening windows.

\noindent\textbf{FD and Jerk Ratio:} FD is the Fr\'echet distance between PCA pose features plus speed features of generated and real motion of the same windows. The jerk ratio is the mean jerk of generated motion divided by that of real motion; we always report it next to FD, because FD rewards jitter.

\noindent\textbf{Lead/Lag:} For each window we cross-correlate the person's loudness with their motion speed and take the signed lag of the peak; negative values mean that motion leads speech. Lags are measured at 33\,ms frame resolution, and sub-frame lags fit a parabola through the peak and its two neighbors; the bootstrap resamples windows and re-peaks the pooled curve, so $[0,0]$ means every resample peaks at the same frame. Intervals are bootstrap 95\% intervals over windows. \Cref{tab:supp_lag} gives the lag of all models decoded by the same causal decoder (the teacher's tokens included), with and without one-sided smoothing. One-sided smoothing adds one to two frames (33 to 67\,ms) to every model.
\begin{table}[tb]
\centering
\small
\begin{tabular}{lcc}
\toprule
Model (causal decoder) & Smoothed & Unsmoothed \\
\midrule
Online base & $+67$ & $+33$ \\
\ours teacher (offline) & $+33$ & $-33$ \\
\ours, fixed $g{=}3.5$ & $0$ & $-33$ \\
\ours & $0$ & $-33$ \\
\bottomrule
\end{tabular}
\caption{Lag of motion behind speech (ms; 33\,ms frames; negative: motion leads) on E3D-Online groups 1--7, with all models decoded by the same causal decoder, with and without one-sided smoothing ($\sigma{=}2.5$). Smoothing delays every model by one or two frames, and \ours is in sync after smoothing.}
\label{tab:supp_lag}
\end{table}

\noindent\textbf{Significance:} Paired bootstrap over windows, on each system's per-window mean over its available draws, as in the main text. Table jerk averages the per-group values, while jerk tests use per-window values; for \ours vs.\ the base, the median jerk is 2.72 vs.\ 2.83 ($-0.109$, $[-0.254, -0.002]$) and the mean jerk differs by $-0.123$ ($[-0.238, -0.009]$).

\subsection{Baselines}
\label{sec:supp_baselines}
\noindent\textbf{Baseline Training on Embody~3D:} EMAGE and Super Star use the same training recordings as our models, converted to their SMPL-X layouts. Each window is turned to face $+Z$ at its first frame, and jaw and face are set to zero, since Embody~3D has no face. LoM and MIBURI use their released checkpoints zero-shot.

EMAGE: its part VQ-VAEs and global-motion autoencoder are fine-tuned from the BEAT2 weights for 30k steps (batch 256, learning rate $10^{-4}$), since the BEAT2 VQs cannot represent sitting and leaning poses (219\,mm reconstruction error on our clips). The audio-to-motion generator is trained from scratch with the released recipe (batch 56, Adam, learning rate $1.5{\times}10^{-4}$) for 100k steps, and we keep the checkpoint with the lowest validation loss (step 88k). We fixed two issues in the released training code: gradient clipping ran before the backward pass, and the masking ratio reached its maximum at step 1; it now rises over 54k steps.

Super Star: released code and configuration, decoding with the Embody~3D EMAGE VQs above. Training stopped at step 120k (about 2.5 GPU-days, about four times our generator's compute) after no validation improvement since step 60k, which we keep (best validation FD).

\noindent\textbf{Online Retrieval:} Online retrieval re-queries every 1\,s with the mean streamed representation heard so far and cross-fades 6 frames into the new clip. To separate switching clips from losing future audio, we also switch every second with a centered 2\,s query of past and future audio (\cref{tab:supp_retrieval}).

\ours is above online retrieval by $+0.101$ ($[+0.071, +0.130]$) and above the centered control by $+0.094$ ($[+0.065, +0.123]$). The control scores close to the past-only 2\,s query (n.s.) and well below whole-window retrieval. Without the cross-fade, retrieval jerks heavily.

The drop from whole-window retrieval comes mostly from switching clips, not from losing future audio. Retrieval has the lowest FD of all systems, since it plays real motion, but it cannot follow the speech within a clip.
\begin{table}[tb]
\centering
\small
\setlength{\tabcolsep}{3pt}
\resizebox{\columnwidth}{!}{%
\begin{tabular}{lccc}
\toprule
Retrieval variant & Speech $\uparrow$ & FD $\downarrow$ & Jerk \\
\midrule
Whole window (offline) & 0.299 & 2.29 & 0.86 \\
Every 1\,s, mean of past audio (online) & 0.231 & 1.55 & 5.63 \\
\;without cross-fade & 0.231 & 3.70 & 17.5 \\
Every 1\,s, last 2\,s of audio & 0.210 & 1.50 & 6.81 \\
Every 1\,s, centered 2\,s (past and future) & 0.237 & 1.39 & -- \\
\midrule
\ours & 0.332 & 4.51 & 2.59 \\
\bottomrule
\end{tabular}}
\caption{Audio nearest-neighbor retrieval of training clips on E3D-Online (groups 1--7). Switching clips every second costs most of the gap to whole-window retrieval, whether the query uses past audio only or also future audio, and \ours is above every online variant.}
\label{tab:supp_retrieval}
\end{table}

\subsection{Real-Motion Seed}
\label{sec:supp_seed}
Earlier versions of our evaluation forced the first second of every window to real motion, as EMAGE does with its seed poses. The main paper reports results without this seed, because it mainly rewards posture. \Cref{tab:supp_seed} gives seeded and unseeded results side by side. On BEAT2, the seed is the first 1\,s (15 frames) of real motion, with the same models, decoding and heading fix as main paper Tab.~3.

With the seed, the real pose at 1\,s held still, without any movement, already scores 0.313 on groups 1--7, while the training-mean pose held still scores 0.083, which is chance. With the seed and the final decoding (adaptive $g\in[2,5]$), \ours gains $+0.173$ ($[+0.148, +0.198]$) over its unseeded score, while the offline teacher barely changes (0.558 vs.\ 0.556). On BEAT2, distillation does not change FGD significantly with the seed, as without it: paired over the 15 recordings, \ours minus the base gives FGD $+0.031$ ($[-0.120, +0.062]$, n.s.) and BC $+0.002$ ($[+0.000, +0.003]$).

The seeded results repeat the unseeded findings (\cref{tab:supp_seed_repeat}). With 60 speakers removed from training (3-run weight average, adaptive $g\in[1.5,5]$, 6 draws), never seeing the speaker costs $-0.014$ ($[-0.048, +0.020]$, n.s.), and distillation adds about $+0.17$ on both unseen and seen speakers. Closing the audio leak and the teacher control order the models as without the seed. With the level-weighted model (0.527), a second training seed gives 0.526, and one unguided forward pass, speech-salient token weights and an anticipatory encoder loss all score lower (0.410 to 0.515).

The seed lifts the online models far more than the offline teacher, and a still real pose alone reaches 0.313. Seeded speech match therefore mostly measures posture, so we report unseeded results.
\begin{table}[tb]
\centering
\small
\setlength{\tabcolsep}{3pt}
\resizebox{\columnwidth}{!}{%
\begin{tabular}{lcccc}
\toprule
 & \multicolumn{2}{c}{Speech $\uparrow$} & \multicolumn{2}{c}{FD $\downarrow$} \\
Embody~3D & Seed & No seed & Seed & No seed \\
\midrule
Real motion & 0.599 & 0.599 & -- & -- \\
Real pose at 1\,s, held & 0.313 & -- & -- & -- \\
Training-mean pose, held & 0.083 & -- & -- & -- \\
Offline teacher & 0.558 & 0.556 & -- & 4.28 \\
Online base & 0.399 & 0.199 & 2.96 & 3.52 \\
\ours & 0.504 & 0.332 & 3.63 & 4.51 \\
\midrule
 & \multicolumn{2}{c}{FGD $\downarrow$} & \multicolumn{2}{c}{BC} \\
BEAT2 & Seed & No seed & Seed & No seed \\
\midrule
Offline teacher & 0.575 & 0.585 & 0.770 & 0.768 \\
Online base, 0\,ms & $0.666\pm0.030$ & 0.710 & 0.782 & 0.783 \\
\ours, 0\,ms & $0.697\pm0.045$ & 0.728 & 0.784 & 0.783 \\
\ours, 67\,ms & 0.646 & 0.609 & 0.786 & 0.786 \\
\ours, 133\,ms & 0.618 & 0.608 & 0.787 & 0.787 \\
\bottomrule
\end{tabular}}
\caption{Results with the first second of every window forced to real motion (seed) and without it (no seed, as in the main paper). E3D-Online: groups 1--7, \ours with 6 samples; seeded jerk 2.50 for the base and 2.44 for \ours. BEAT2: 5 draws, 10 for the seeded 0\,ms rows ($\pm$: standard deviation over draws). Holding the real pose at 1\,s still already scores 0.313, far above chance (0.083), and the seed lifts the online models far more than the offline teacher, so seeded speech match mainly rewards posture.}
\label{tab:supp_seed}
\vspace{0.8em}
\centering
\small
\setlength{\tabcolsep}{3pt}
\resizebox{\columnwidth}{!}{%
\begin{tabular}{lcc}
\toprule
Check (E3D-Online, groups 1--7) & Seed & No seed \\
\midrule
Unseen speakers: retrained vs.\ trained on them & 0.490 vs.\ 0.504 & 0.310 vs.\ 0.310 \\
Distillation gain, unseen / seen speakers & $+0.168$ / $+0.164$ & $+0.176$ / $+0.154$ \\
Audio leak: full-window / streamed / retrained & 0.491 / 0.227 / 0.399 & 0.432 / 0.092 / 0.199 \\
Teacher control: base / no-future / privileged & 0.399 / 0.433 / 0.530 & 0.199 / 0.276 / 0.371 \\
\bottomrule
\end{tabular}}
\caption{Main findings with and without the real-motion seed (speech match). Every finding keeps its direction with the seed, although seeded scores are higher throughout because the seed rewards posture.}
\label{tab:supp_seed_repeat}
\end{table}

\section{User Study}
\label{sec:supp_study}
\noindent\textbf{Setup:} Raters compare \ours with EMAGE, MIBURI and real motion on 16 windows from groups 1--7: 8 where the person speaks and 8 where the person listens, all with a standing person who moves. EMAGE is the strongest prior method of main paper Tab.~4 that we could retrain on Embody~3D (offline, 2.00\,s audited look-ahead). MIBURI is the other streaming system (causal, 0.04\,s look-ahead; released model, zero-shot). We left out three systems. LoM is also offline, and its released model gave no output for one of the 16 windows. Super Star moves far more jerkily than any other system (jerk ratio 5.7), so its comparison would be trivial. StreamTalk is evaluated on BEAT2 only. Every system uses its first sample.

The study does not ask about posture, and a crouching avatar biases raters. A window is therefore used only if every compared system, real motion included, keeps the pelvis at or above 0.85 times the standing height (above the lowest foot joint) in every frame, and at or above 0.8 times in at least 95\% of frames.

\begin{figure}[tb]
\centering
\includegraphics[width=\linewidth]{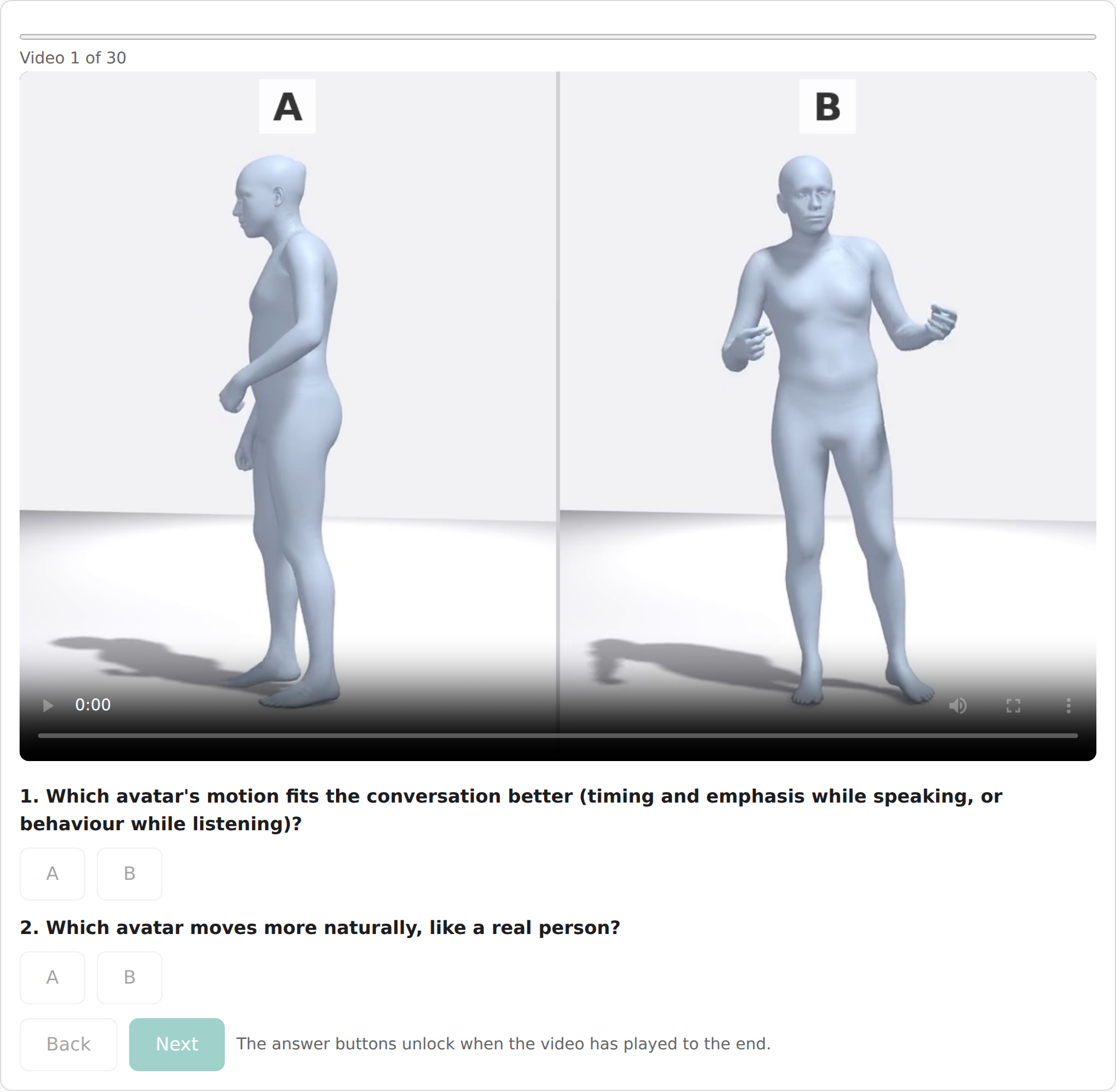}
\caption{The rating page of the user study, as raters saw it (one of 30 pairs per rater). Each pair plays two 10\,s clips of the same person, A and B, side by side with the conversation audio, and raters answer the fit and naturalness questions for every pair.}
\label{fig:supp_study_page}
\end{figure}

The study was conducted under an approved Institutional Review Board (IRB) protocol. Fifteen graduate students volunteered as raters. They were told the purpose of the study and were given no information that could bias their judgments.
The 3 comparisons over 16 windows give 48 pairs. Each rater sees 30 of them, 5 from each comparison and subset, in random order and with random sides per session. Each pair shows two 10\,s clips side by side with the conversation audio (\cref{fig:supp_study_page}). For each pair, raters answer two questions: ``Which avatar's motion fits the conversation better (timing and emphasis while speaking, or behaviour while listening)?'' (fit) and ``Which avatar moves more naturally, like a real person?'' (natural). The 15 raters gave 450 answers; none was dropped (all took at least 5\,s).

\noindent\textbf{Statistics:} Preference is the share of answers that choose \ours. 95\% intervals come from a crossed bootstrap over raters and windows (20,000 resamples). The $p$-value is a two-sided sign test on the per-window majority against 50\%, ties excluded.

\noindent\textbf{Results:} \Cref{tab:supp_study} gives the preference over all windows and by subset. Against EMAGE, raters choose \ours in over 90\% of answers for both questions and in every window. Against MIBURI, they prefer \ours for fit (70.0\%, $p{=}0.039$), more clearly while speaking than while listening. Against real motion, \ours is chosen in 42.0\% of answers for fit and 36.0\% for naturalness.

\begin{table}[tb]
\centering
\small
\setlength{\tabcolsep}{3pt}
\resizebox{\columnwidth}{!}{%
\begin{tabular}{llccccc}
\toprule
\ours vs. & Question & All [95\% CI] & Speak & Listen & Windows & $p$ \\
\midrule
EMAGE & fit & 92.7 [82.8, 99.2] & 90.7 & 94.7 & 16/0 & $<$0.001 \\
 & natural & 93.3 [84.0, 99.3] & 92.0 & 94.7 & 16/0 & $<$0.001 \\
MIBURI & fit & 70.0 [53.7, 84.6] & 74.7 & 65.3 & 10/2 & 0.039 \\
 & natural & 62.0 [42.9, 79.2] & 68.0 & 56.0 & 10/3 & 0.092 \\
Real motion & fit & 42.0 [21.8, 62.8] & 41.3 & 42.7 & 3/11 & 0.057 \\
 & natural & 36.0 [17.3, 56.8] & 33.3 & 38.7 & 2/12 & 0.013 \\
\bottomrule
\end{tabular}}
\caption{User study: share of answers (\%) that prefer \ours over all 16 windows and on the 8 speaking and 8 listening windows, with 95\% intervals from a crossed bootstrap over raters and windows. Windows: windows where most answers prefer \ours / the other system (ties excluded); $p$: sign test over windows. Raters prefer \ours to EMAGE and, for fit, to MIBURI, and prefer real motion, significantly for naturalness.}
\label{tab:supp_study}
\end{table}

\noindent\textbf{Discussion:} Raters strongly prefer \ours over EMAGE, prefer it over the streaming MIBURI for fit to the speech but not significantly for naturalness, and prefer real motion in most windows, significantly for naturalness ($p{=}0.013$) but not for fit ($p{=}0.057$).

\section{Additional Results}
\label{sec:supp_results}
Each subsection extends the main-paper experiment of the same name: the cost of closing the audio leak (\cref{sec:supp_leak}), distillation on BEAT2, robustness checks of the E3D-Online comparison, timing, streaming over long tracks, and further ablations.

\subsection{Look-ahead Audit Results}
\label{sec:supp_leak}
We test what closing the audio leak costs. The near-offline model (\cref{sec:supp_audit}) is trained and evaluated on full-window representations. We then feed it streamed representations without retraining, and finally retrain it on streamed representations, which gives the online base (E3D-Online groups 1--7, 3 samples; \cref{tab:supp_leak}).

With full-window representations, the model scores speech match 0.432. With streamed representations, it drops to 0.092 ($-0.340$, $[-0.371, -0.311]$) and its FD nearly doubles. Retraining recovers 0.199.

Most of the near-offline model's apparent skill came from future audio. Retraining recovers less than half of it, and this is the gap that distillation addresses.
\begin{table}[tb]
\centering
\small
\setlength{\tabcolsep}{3pt}
\resizebox{\columnwidth}{!}{%
\begin{tabular}{llccc}
\toprule
Trained on & Evaluated on & Speech $\uparrow$ & FD $\downarrow$ & Jerk \\
\midrule
Full-window & full-window (leaks) & 0.432 & 3.63 & 2.60 \\
Full-window & streamed & 0.092 & 7.04 & 3.20 \\
Streamed (online base) & streamed & 0.199 & 3.52 & 2.70 \\
\bottomrule
\end{tabular}}
\caption{Closing the audio leak on E3D-Online (groups 1--7, no real-motion seed, 3 samples). A model trained and evaluated with full-window representations loses most of its speech match once it receives only streamed representations, and retraining recovers less than half of it, so its original score relied on future audio.}
\label{tab:supp_leak}
\end{table}

\subsection{Comparison on BEAT2}
\label{sec:supp_beat2}
We test distillation on BEAT2. We compare the online base, \ours, and the full E3D-Online recipe (guided target with $g_T{=}1.5$ and predict-ahead training; 3-run weight average), all at 0\,ms, with a paired bootstrap over the 15 test recordings and 5 draws each (\cref{tab:supp_beat2}). On BEAT2, \ours uses plain forward-KL distillation, because validation preferred it to the full recipe (FGD 0.767 vs.\ 0.795).

\ours and the base are within noise in FGD ($+0.02$, $[-0.10, +0.06]$) and equal in BC (0.783). The full recipe gives FGD 0.820, in line with validation.

Distillation is designed to improve speech-motion alignment and timing, and BEAT2 measures neither. On E3D-Online, where we can measure both, distillation raises speech match from 0.199 to 0.332 ($+0.133$, $[+0.115, +0.150]$) and removes the 67\,ms lag of the base (main paper Tab.~4 and Sec.~6.5). BEAT2 has no retrieval metric, its lag cannot be measured (the 95\% interval of the lag of real motion alone spans $[-467, +533]$\,ms), and the BC of both models is already above that of real motion. Its FGD comes from 15 recordings of one speaker and varies by up to 0.17 between draws of the same model. On BEAT2, distillation therefore keeps the distribution quality of the base, and \ours still beats StreamTalk at zero look-ahead (0.728 vs.\ 0.895, main paper Tab.~3).
\begin{table}[tb]
\centering
\small
\begin{tabular}{lcc}
\toprule
Model (BEAT2, 0\,ms) & FGD $\downarrow$ & BC \\
\midrule
Real motion & 0 & 0.744 \\
Online base & 0.710 & 0.783 \\
\ours (plain forward KL) & 0.728 & 0.783 \\
Full E3D-Online recipe & 0.820 & 0.783--0.786 \\
\bottomrule
\end{tabular}
\caption{Distillation on BEAT2 (test set, 15 recordings, 5 draws, no real-motion seed). \ours keeps the FGD and BC of the online base within noise, with a BC above that of real motion. BEAT2 has no speech-match or lag metric, the two measures that distillation improves on E3D-Online (main paper Tab.~4); the full E3D-Online recipe was rejected on validation.}
\label{tab:supp_beat2}
\end{table}

\subsection{Comparison on E3D-Online}
We check that the E3D-Online results do not depend on the matcher, split them by subset, test speakers unseen in training, test what EMAGE's score rests on, and analyze the FD of \ours.

\noindent\textbf{Second Matcher:} The main matcher is our evaluation metric, and we also used it on group 0 to choose recipes and the guidance range. The final model may therefore be tuned to it. The second matcher has the same architecture but was trained with a different seed and never used for any choice, so it tests whether our results depend on the main matcher (\cref{tab:supp_match}, no real-motion seed).

The second matcher ranks the systems as the main matcher does; only Super Star and LoM, both near chance, swap places. \ours scores 0.326 with the second matcher against 0.332 with the main one, and the base 0.204 against 0.199. On the 366 windows that Super Star and LoM produced, \ours scores 0.335 against 0.103 for LoM (main matcher, window-weighted).

Our results therefore do not depend on the main matcher: a matcher never used for any choice gives the same ranking and nearly the same scores.
\begin{table}[tb]
\centering
\small
\setlength{\tabcolsep}{3pt}
\begin{tabular}{lccc}
\toprule
Method & Main & Second & WavLM \\
\midrule
Real motion & 0.599 & 0.625 & 0.652 \\
\ours teacher (offline) & 0.556 & 0.487 & 0.530 \\
\ours & 0.332 & 0.326 & 0.333 \\
Online base & 0.199 & 0.204 & 0.206 \\
Whole-window retrieval & 0.299 & 0.306 & 0.276 \\
EMAGE & 0.166 & 0.144 & 0.137 \\
Super Star & 0.127 & 0.097 & 0.102 \\
LoM (zero-shot) & 0.119 & 0.101 & 0.127 \\
MIBURI (zero-shot) & 0.080 & 0.076 & 0.093 \\
\midrule
Guided target (no predict-ahead) & -- & -- & 0.395 \\
No-future teacher distillation & -- & -- & 0.295 \\
Online retrieval & -- & -- & 0.217 \\
Real motion of another window & -- & -- & 0.110 \\
\bottomrule
\end{tabular}
\caption{Speech match on E3D-Online groups 1--7 (no real-motion seed) with three matchers: the main matcher, a second matcher of the same architecture trained with a different seed, and an independent matcher on WavLM-large layer 12 instead of HuBERT (chance 0.083; Super Star and LoM: 366 windows; --: not scored). All three matchers rank the systems in the same order, except systems near chance, so the ranking does not depend on the HuBERT representations that our models also use.}
\label{tab:supp_match}
\end{table}

\noindent\textbf{Independent Matcher:} Our models and both matchers above read HuBERT representations. We therefore also trained a matcher on WavLM-large layer 12 with the same protocol (seed 0; third column of \cref{tab:supp_match}). On held-out training clips, it picks the correct 3\,s audio crop among the three crops of the same clip as often as the HuBERT matcher (43.6\% vs.\ 43.2\%, chance 33.3\%).

The WavLM matcher ranks the systems as the HuBERT matchers do, and every paired difference keeps its sign. For example, \ours is above the base by $+0.127$ ($[+0.108, +0.147]$) and above whole-window retrieval by $+0.057$ ($[+0.019, +0.094]$), and the privileged teacher is above the no-future teacher by $+0.100$ ($[+0.078, +0.122]$).

The ranking does not depend on the HuBERT representations that our models also read.

\noindent\textbf{Subsets and Diversity:} \Cref{tab:supp_subsets} splits the main-matcher speech match into speaking and listening windows and gives diversity as a ratio to real motion.

\ours's advantage over whole-window retrieval comes from speaking windows ($+0.105$); while listening, retrieval is ahead (0.322 vs.\ 0.285). The diversity of \ours is close to that of the base.

Listening motion is less tied to the audio, so real clips retrieved by audio match it well. While speaking, the motion follows the words, and generating it from the speech helps more.
\begin{table}[tb]
\centering
\small
\setlength{\tabcolsep}{3pt}
\begin{tabular}{lcccc}
\toprule
 & \multicolumn{2}{c}{Speech $\uparrow$} & \multicolumn{2}{c}{Diversity (ratio)} \\
Method & Speaking & Listening & Within & Across \\
\midrule
Real motion & 0.636 & 0.562 & 1 & 1 \\
\ours teacher (offline) & -- & -- & 0.94 & 0.80 \\
\ours & 0.379 & 0.285 & 0.90 & 0.74 \\
Online base & 0.243 & 0.155 & 1.00 & 0.77 \\
Whole-window retrieval & 0.274 & 0.322 & 0.84 & 1.05 \\
EMAGE & -- & -- & 0.22 & 1.14 \\
\bottomrule
\end{tabular}
\caption{Speaking and listening subsets of E3D-Online (groups 1--7, main matcher, window-weighted) and diversity within and across windows as a ratio to real motion. \ours beats retrieval of real clips while speaking but not while listening, and its diversity is close to that of the base.}
\label{tab:supp_subsets}
\end{table}

\noindent\textbf{Unseen Speakers:} We removed 60 evaluation speakers from all training and retrained the whole chain (teacher, online model, distillation); 108 of the 420 evaluation windows are theirs (\cref{tab:supp_spk}). This chain is cheaper than the main one: the streamed fine-tuning of the base stopped early after 4 epochs (main: 12), and \ours averages 3 distillation runs (main: 10).

On the unseen speakers, \ours scores the same as the model trained on them (0.310 for both; $+0.001$, $[-0.028, +0.029]$, n.s.). Distillation adds $+0.176$ ($[+0.136, +0.219]$) on unseen and $+0.154$ ($[+0.130, +0.180]$) on seen speakers.

\ours does not rely on having seen the speaker. The cheaper chain likely explains its weaker base and the small cost on seen speakers ($-0.023$, $[-0.041, -0.005]$).
\begin{table}[tb]
\centering
\small
\resizebox{\columnwidth}{!}{%
\begin{tabular}{llccc}
\toprule
Model & Training data & All (420) & Unseen (108) & Other (312) \\
\midrule
Base & without the 60 & 0.155 & 0.134 & 0.162 \\
\ours & without the 60 & 0.315 & 0.310 & 0.316 \\
Base & all & 0.199 & 0.182 & 0.205 \\
\ours & all & 0.332 & 0.310 & 0.339 \\
\bottomrule
\end{tabular}}
\caption{Speech match with 60 evaluation speakers removed from training (E3D-Online groups 1--7, no real-motion seed). \ours without the 60 speakers averages 3 distillation runs. Retrained without them, \ours scores about the same on the unseen speakers as on the others (0.310 vs.\ 0.316) and as the model trained on them (0.310), so it does not rely on having seen the speaker.}
\label{tab:supp_spk}
\end{table}

\noindent\textbf{EMAGE Starting Pose and Future Audio:} EMAGE starts every window from 4 real seed frames and observes 2\,s of future audio. We replace the seed frames by the mean training pose (with the real heading and height). Separately, we remove its future audio without retraining (67\,ms chunks, each generated with the audio after the chunk end set to zero; \cref{tab:supp_emage}).

With the mean pose, EMAGE's speech match drops from 0.166 to 0.092 and its FD rises from 6.05 to 15.38. Without future audio, speech match is unchanged ($+0.004$, n.s.), and jerk doubles through the chunk seams.

EMAGE's speech match comes from the real starting pose, which a live system does not have, not from its future audio. Even with the real pose, its FD is higher than that of \ours (6.05 vs.\ 4.51), and it holds similar poses within a window (within-window diversity 0.22 of real, \cref{tab:supp_subsets}).
\begin{table}[tb]
\centering
\small
\resizebox{\columnwidth}{!}{%
\begin{tabular}{lccc}
\toprule
EMAGE variant & Speech $\uparrow$ & FD $\downarrow$ & Jerk \\
\midrule
Real seed frames, full audio (main) & 0.166 & 6.05 & 1.19 \\
Mean-pose seed frames & 0.092 & 15.38 & 1.39 \\
Real seed frames, no future audio & 0.170 & 5.68 & 2.37 \\
\bottomrule
\end{tabular}}
\caption{EMAGE on E3D-Online (groups 1--7, one draw) with its 4 seed frames replaced by the mean training pose, or with its future audio removed (not retrained). Without the real starting pose, its speech match drops to 0.092, while removing the future audio changes nothing significantly, so EMAGE's score rests on the real starting pose.}
\label{tab:supp_emage}
\end{table}

\noindent\textbf{What Raises FD:} \ours has a higher FD than the online base (4.51 vs.\ 3.52). We split FD into a pose part (16 pose principal components) and a speed part (4 body-part speeds), and the pose part into its mean and covariance terms (\cref{tab:supp_fd}).

The rise is mainly in the pose covariance (1.30 to 1.99), with a smaller rise in the speed part (1.72 to 1.90). Per body part, the speeds of \ours are as close to real as those of the base or slightly lower.

Most of the FD rise of \ours comes from a wider distribution of postures, not from faster or jittery motion.
\begin{table}[tb]
\centering
\small
\begin{tabular}{lcccc}
\toprule
Model & Pose & Pose mean & Pose cov. & Speed \\
\midrule
Online base & 1.76 & 0.46 & 1.30 & 1.72 \\
\ours & 2.56 & 0.57 & 1.99 & 1.90 \\
Guided target & 2.72 & -- & -- & 1.77 \\
Offline teacher$^\dagger$ & 1.91 & -- & -- & 2.33 \\
\bottomrule
\end{tabular}
\caption{FD split into a pose part (16 pose principal components, with its mean and covariance terms) and a speed part (4 body-part speeds) on E3D-Online groups 1--7. $^\dagger$Own decoder. Most of the FD rise of \ours over the base is in the pose covariance, so it comes from a wider posture distribution rather than from faster motion.}
\label{tab:supp_fd}
\end{table}

\subsection{Speech-Motion Timing}
We measure how strongly motion speed follows loudness, and refine the lags of main paper Sec.~6.5 to sub-frame resolution.

\begin{figure}[tb]
\centering
\includegraphics[width=\linewidth]{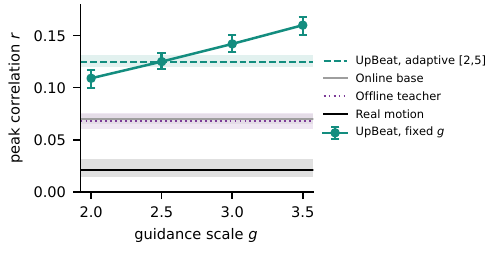}
\caption{Loudness-speed coupling on E3D-Online (peak correlation $r$ of the mean cross-correlation curve; groups 1--7, no real-motion seed) for \ours with fixed guidance scales, with bootstrap 95\% intervals; lines and bands show the other systems. Coupling rises with the guidance scale, and every generator, the offline teacher included, couples more strongly than real motion.}
\label{fig:supp_coupling}
\end{figure}

\noindent\textbf{Loudness-Speed Coupling:} We take the peak correlation $r$ of the mean loudness-speed curve on groups 1--7 (no real-motion seed; bootstrap 95\% intervals), for all systems and for \ours with fixed guidance scales (\cref{fig:supp_coupling}).

Real motion couples weakly ($r{=}0.021$). The offline teacher (0.068) and the online base (0.070) couple about 3 times more, and \ours more still (0.125). With fixed guidance, the coupling of \ours rises steadily with the scale, from 0.109 at $g{=}2$ to 0.160 at $g{=}3.5$.

Classifier-free guidance amplifies the audio-conditioned part of the distribution, so coupling rises with the guidance scale, and every generator couples more than real people. Speech match does not simply track coupling: the teacher (0.556) and retrieval (0.299) score far above the base (0.199) with the same or lower coupling.

\noindent\textbf{Sub-Frame Lag:} \Cref{tab:supp_subframe} refines the lags between frames (\cref{sec:supp_bench}) and adds the median of each window's own lag.

Real motion leads the speech on the pooled curve ($-300$\,ms), but per window its lag varies widely (47\% of windows lead), and its median is not significantly negative. \ours is in sync on the pooled curve ($-1.7$\,ms, $[-6.6, +3.1]$).

The lead of real motion is a property of the average curve, not of most single windows, and \ours matches the pooled timing without any future audio.
\begin{table}[tb]
\centering
\small
\setlength{\tabcolsep}{3pt}
\resizebox{\columnwidth}{!}{%
\begin{tabular}{lcc}
\toprule
Model & Pooled curve & Per-window median \\
\midrule
Real motion & $-300.1$ $[-355.3, -55.5]$ & $+44.9$ $[-44.2, +131.1]$ \\
Offline teacher$^\dagger$ & $-83.7$ $[-107.2, -61.7]$ & $-39.9$ $[-69.9, -7.9]$ \\
Online base & $+66.3$ $[+53.3, +79.7]$ & $+80.4$ $[+64.0, +96.0]$ \\
Guided target & $+25.2$ $[+18.7, +31.5]$ & $+27.3$ \\
+ predict-ahead & $-13.2$ $[-19.9, -7.3]$ & $-11.9$ $[-22.1, -1.4]$ \\
\ours & $-1.7$ $[-6.6, +3.1]$ & $+12.2$ $[+2.5, +20.7]$ \\
\bottomrule
\end{tabular}}
\caption{Sub-frame lag of motion behind speech (ms, negative: motion leads; 95\% intervals) on E3D-Online groups 1--7, from the peak of the mean curve over windows and as the median of each window's own peak. $^\dagger$Own decoder. Real motion leads on average over windows, but its per-window median is not significantly negative; \ours is in sync on the pooled curve.}
\label{tab:supp_subframe}
\end{table}

\subsection{Streaming and Runtime}
\label{sec:supp_stream}
We stream \ours continuously over 20 held-out 60\,s tracks (3 draws) and 20 tracks of at least 130\,s (1 draw), and compare with windows generated independently on the same audio (\cref{tab:supp_drift}). Segment FD uses 20 samples per 10\,s segment, so it runs higher than the 4.51 of single windows.

FD per segment varies but shows no upward trend over 60 or 120\,s. The seam jump between windows is 0.88 to 0.94, against about 20 for independent windows. The speed ratio rises late in the long tracks (up to 1.45), but independent windows on the same audio rise equally (up to 1.49).

The stream does not drift: the late rise in speed follows the audio. Continuity costs about 1 FD against independent windows, which in turn jump at every seam. Runtime is in \cref{sec:supp_impl}.
\begin{table}[tb]
\centering
\small
\setlength{\tabcolsep}{3pt}
\resizebox{\columnwidth}{!}{%
\begin{tabular}{lcccccc}
\toprule
Segment (s) & 0--10 & 10--20 & 20--30 & 30--40 & 40--50 & 50--60 \\
\midrule
60\,s stream (3 draws) & 5.39 & 6.37 & 5.12 & 5.21 & 6.24 & 5.58 \\
120\,s stream, minute 1 & 4.22 & 7.36 & 5.37 & 4.91 & 4.73 & 4.21 \\
120\,s stream, minute 2 & 5.60 & 4.01 & 5.41 & 4.70 & 4.86 & 5.44 \\
Independent windows, 60\,s & \multicolumn{6}{c}{4.3 to 5.7 per segment} \\
\midrule
Seam jump & \multicolumn{3}{c}{60\,s: 0.88--0.92 (indep.\ 20.8--21.8)} & \multicolumn{3}{c}{120\,s: 0.94 (indep.\ 19.2)} \\
\bottomrule
\end{tabular}}
\caption{FD per 10\,s segment of continuous streams of \ours (20 held-out tracks, no real-motion seed, no resets). FD varies between segments but shows no upward trend over 60 or 120\,s, and the seam jump between windows is about 20 times smaller than for independently generated windows, so the stream neither drifts nor jumps.}
\label{tab:supp_drift}
\end{table}

\subsection{Ablation Study}
\label{sec:supp_ablation}
We isolate the role of future audio in distillation, check run-to-run variance, compare guidance rules and uncertainty measures, test decoder look-ahead, smoothing and audio look-ahead, and list the variants we tried and did not keep (\cref{tab:supp_neg}).
\begin{table*}[t]
\centering
\small
\setlength{\tabcolsep}{4pt}
\begin{tabular}{llccccc}
\toprule
Variant & Regime & Speech $\uparrow$ & FD $\downarrow$ & Jerk & Reference (speech / FD / jerk) & Difference, 95\% CI \\
\midrule
Speech-salient token weights & U & 0.391 & 4.99 & 2.98 & guided-target model, 0.380 & $+0.011$, $[-0.010, +0.033]$ \\
Anticipatory encoder loss & U & 0.365 & 4.82 & 2.57 & level-weighted model, 0.376 & $-0.011$, n.s. \\
One unguided pass ($g{=}1$) & U & 0.166 & 4.54 & 2.49 & level-weighted, $g{=}3.5$, 0.376 & $-0.210$, $[-0.235, -0.184]$ \\
Off-policy, guided target & U & 0.301 & 3.91 & 3.41 & on-policy, 0.380 / 4.54 / 2.70 & $-0.078$, $[-0.100, -0.057]$ \\
Off-policy, plain forward KL & U & 0.193 & 3.88 & 2.45 & on-policy, 0.215 / 3.96 / 2.36 & $-0.022$, $[-0.043, -0.001]$ \\
Reverse KL & U & 0.211 & 4.42 & 2.12 & forward KL, 0.215 / 3.96 / 2.36 & $-0.004$, $[-0.026, +0.018]$ \\
TIP token selection & S & 0.461 & 3.67 & -- & without it, 0.504 / 3.69 & -- \\
Softened teacher ($T{=}1.3$) & S & 0.263 & 3.06 & -- & -- & -- \\
GRPO, speech-match reward & S & 0.463 & 3.74 & -- & reverse KL 0.3 alone, 0.504 / 3.69 & -- \\
Partner audio input & S & 0.426 & 3.34 & -- & matched control, 0.450 / 3.31 & -- \\
\bottomrule
\end{tabular}
\caption{Variants we tried and did not keep; none beats the final recipe. Regime U: unseeded runs on E3D-Online groups 1--7 with the causal decoder. Regime S: older runs on group 0 with the real-motion seed, the symmetric decoder and 3 draws; numbers from the two regimes are not comparable. The guided-target (0.380) and level-weighted (0.376) models are those of main paper Tab.~5. Differences are variant minus reference, paired over windows.}
\label{tab:supp_neg}
\end{table*}

\noindent\textbf{Teacher Without Future Audio:} We distill from a teacher that does not hear the future: the online base itself (zero look-ahead, used as teacher with guidance 3.5). It differs from the privileged teacher in its training too, not only in future audio. Each teacher is distilled with three training seeds and evaluated on groups 1--7 without the real-motion seed (\cref{tab:supp_nofuture}).

Distilling from the no-future teacher raises speech match from 0.199 to 0.276 ($+0.078$, $[+0.063, +0.092]$). The privileged teacher adds $+0.095$ ($[+0.079, +0.110]$) more, at a higher FD and a lower jerk.

About 55\% of the distillation gain needs the future audio, and the rest comes from guided on-policy training.
\begin{table}[tb]
\centering
\small
\setlength{\tabcolsep}{3pt}
\resizebox{\columnwidth}{!}{%
\begin{tabular}{lcccc}
\toprule
Model & Speech $\uparrow$ & FD $\downarrow$ & Jerk & Lag (ms) \\
\midrule
Online base & 0.199 & 3.52 & 2.70 & $+67$ \\
Distilled, no-future teacher & 0.276 & 3.63--3.73 & 2.85--2.90 & $+33$ \\
Distilled, privileged teacher & 0.371 & 4.54--4.71 & 2.70--2.83 & $+33$ \\
\bottomrule
\end{tabular}}
\caption{Distillation from a teacher without future audio (the online base) and from the privileged teacher on E3D-Online (groups 1--7, no real-motion seed; 3 training runs each, speech match averaged and ranges over runs). Both teachers improve on the base, but the privileged teacher adds more than the no-future teacher gains, so about 55\% of the gain needs the future audio.}
\label{tab:supp_nofuture}
\end{table}

\noindent\textbf{Run-to-Run Variance:} We repeated the main ablation steps with 3 training runs each ($g{=}3.5$, 3 draws; \cref{tab:supp_runs}), and built two independent weight averages of 5 runs each.

Every step's direction repeats in all 3 runs, and runs of the same step differ by at most 0.014. Predict-ahead training costs 0.006 speech match on average over the runs (0.022 in the single run of main paper Tab.~5) and moves the sub-frame lag from about $+28$ to about $-9$\,ms in every run. The two weight averages give 0.327 and 0.328 (difference $-0.001$, n.s.), each about $+0.13$ above the base.

The ablation steps and the weight average are stable across training runs, and the cost of predict-ahead training in main paper Tab.~5 is the largest of the three runs.
\begin{table}[tb]
\centering
\small
\setlength{\tabcolsep}{3pt}
\resizebox{\columnwidth}{!}{%
\begin{tabular}{lccc}
\toprule
Step (3 runs) & Speech $\uparrow$ & FD $\downarrow$ & Lag (ms) \\
\midrule
Guided rollouts & .252 / .253 / .248 & 4.17 / 4.12 / 4.07 & $+102$ / $+81$ / $+91$ \\
Guided target & .380 / .366 / .368 & 4.54 / 4.54 / 4.71 & $+25$ / $+30$ / $+28$ \\
+ predict-ahead & .358 / .369 / .367 & 4.65 / 4.68 / 4.61 & $-13$ / $-5$ / $-8$ \\
Guided target + RVQ-level weights & .376 / .386 / .391 & 4.66 / 4.61 / 4.70 & $+28$ / $+24$ / $+23$ \\
\midrule
Weight average of 5 runs (2 sets) & .327 / .328 & 4.46 / 4.48 & -- \\
\bottomrule
\end{tabular}}
\caption{Ablation steps of main paper Tab.~5 repeated with 3 training runs each (E3D-Online groups 1--7, $g{=}3.5$, 3 draws; sub-frame lag). The first run of each step is the one in main paper Tab.~5. Every step's direction repeats in all runs, runs of one step differ by at most 0.014 speech match, and two independent 5-run weight averages agree within 0.001.}
\label{tab:supp_runs}
\end{table}

\noindent\textbf{Fixed vs.\ Adaptive Guidance:} \Cref{tab:supp_guid} compares adaptive guidance with fixed scales on \ours (fresh groups 1--7, 420 windows, no real-motion seed). The range $[2,5]$ was chosen among $[1.5,5]$, $[2,5]$ and $[2.5,5]$ on the selection group 0, where it beat fixed $g{=}2$, 2.5 and 3.5 (Group 0 column). Fixed $g{=}2.75$ and 3.0 were added after the range was chosen; group 0 is noisy (60 windows, 3 samples).

On groups 1--7, adaptive $[2,5]$ matches the speech match of fixed $g{=}2.75$ ($-0.003$, $[-0.018, +0.012]$) with lower median jerk ($-0.120$, $[-0.209, -0.035]$). Against $g{=}2.5$ and 3.0, neither difference is significant. The larger fixed scale $g{=}3.5$ raises speech match ($+0.041$) but also FD and jerk.

We keep adaptive guidance for three reasons. (a) At equal speech match it gives lower jerk than fixed scales. (b) It replaces one global scale with a range, so it is less sensitive to the exact value. (c) It adds no cost and no look-ahead, since the entropy comes from logits already computed at the current step.
\begin{table}[tb]
\centering
\small
\resizebox{\columnwidth}{!}{%
\begin{tabular}{lcccc}
\toprule
Guidance & Speech $\uparrow$ & Group 0 & FD $\downarrow$ & Jerk \\
\midrule
Fixed $g{=}2$ & 0.272 & 0.278 & 4.31 & 2.60 \\
Adaptive $g\in[1.5,5]$ & 0.297 & 0.298 & 4.43 & 2.59 \\
Fixed $g{=}2.5$ & 0.323 & 0.285 & 4.43 & 2.63 \\
Adaptive $g\in[2,5]$ (\ours) & 0.332 & 0.331 & 4.51 & 2.59 \\
Fixed $g{=}2.75$$^\ast$ & 0.335 & 0.381 & 4.50 & 2.69 \\
Fixed $g{=}3.0$$^\ast$ & 0.346 & 0.320 & 4.47 & 2.67 \\
Fixed $g{=}3.5$ & 0.372 & 0.315 & 4.62 & 2.77 \\
Adaptive $g\in[2.5,5]$ & -- & 0.317 & -- & -- \\
\bottomrule
\end{tabular}}
\caption{Fixed and adaptive guidance for \ours on E3D-Online (420 held-out windows, no real-motion seed; 6 samples per row, 3 for fixed $g{=}2$). Larger fixed scales raise speech match but also jerk, and adaptive guidance has the lowest jerk among settings with similar speech match. Group 0: speech match on the selection group (60 windows, 3 samples), where the range was chosen. $^\ast$Added after the range was chosen.}
\label{tab:supp_guid}
\end{table}

\noindent\textbf{Uncertainty Measure:} We compare three ways to set the scale within the same range $[2,5]$ (6 draws each; \cref{tab:supp_unc}). The scale follows the per-frame entropy of \ours, the per-frame confidence $1-\max p$, or a window-level running mean of the entropy.

All three rules give similar speech match, FD and lag; the confidence rule is slightly higher in speech match ($+0.014$, $[-0.001, +0.029]$, n.s.).

Which uncertainty sets the scale matters little. All three give lower jerk than fixed scales of equal speech match on the same basis ($g{=}2.75$: 2.70; $g{=}3$: 2.67), so the gain comes from adapting the scale, not from the exact measure.
\begin{table}[tb]
\centering
\small
\setlength{\tabcolsep}{3pt}
\begin{tabular}{lcccc}
\toprule
Scale set by & Speech $\uparrow$ & FD $\downarrow$ & Jerk & Lag (ms) \\
\midrule
Per-frame entropy (\ours) & 0.332 & 4.51 & 2.57 & $-1.7$ \\
Per-frame confidence & 0.345 & 4.53 & 2.62 & $-3.5$ \\
Window-level entropy & 0.332 & 4.50 & 2.60 & $+3.7$ \\
\bottomrule
\end{tabular}
\caption{Uncertainty measures for adaptive guidance on E3D-Online (groups 1--7, no real-motion seed, range $[2,5]$, 6 draws; jerk as the mean over draws, so it differs slightly from \cref{tab:supp_guid}). The three rules perform alike, so the benefit comes from adapting the scale rather than from the exact measure.}
\label{tab:supp_unc}
\end{table}

\noindent\textbf{Decoder Look-ahead:} We compare causal decoders that wait for 0 or 2 later tokens (0 or 133\,ms), with and without the jitter penalty (\cref{tab:supp_dec}).

Waiting for later tokens lowers jerk and BEAT2 FGD but does not change speech match significantly (133\,ms vs.\ 0\,ms: $+0.008$, $[-0.010, +0.026]$). Jitter-free decoders lower jerk further but raise FD. Stronger one-sided smoothing ($\sigma{=}4$) on BEAT2 lowers the jerk of \ours from 3.90 to 2.50 at nearly the same FGD (0.733 vs.\ 0.728) and BC (0.784).

The speech alignment of \ours does not come from decoder look-ahead, so the 0\,ms decoder loses no alignment. Its BC above real motion (0.783 vs.\ 0.744) is not caused by jitter, since smoothing leaves it unchanged.
\begin{table}[tb]
\centering
\small
\begin{tabular}{lcccc}
\toprule
Decoder & Speech $\uparrow$ & FD $\downarrow$ & Jerk & FGD $\downarrow$ \\
\midrule
Causal, 0\,ms (\ours) & 0.332 & 4.51 & 2.59 & 0.728 \\
Causal, 133\,ms & 0.340 & 4.61 & 2.10 & 0.608 \\
Jitter-free, 0\,ms & 0.317 & 5.21 & 1.51 & 0.811 \\
Jitter-free, 133\,ms & 0.323 & 4.75 & 1.44 & 0.627 \\
\bottomrule
\end{tabular}
\caption{Decoder look-ahead: speech match, FD and jerk on E3D-Online (groups 1--7, no real-motion seed) and FGD on BEAT2. Waiting for later motion tokens lowers jerk and BEAT2 FGD but does not change speech match significantly; jitter-free decoders lower jerk further but raise FD.}
\label{tab:supp_dec}
\end{table}

\noindent\textbf{Body-Only Smoothing:} The output smoothing is a one-sided (past-only) Gaussian, so it adds no look-ahead. We raise its width for the body from $\sigma{=}2.5$ to 3, with the hands unchanged (E3D-Online groups 1--7, 6 samples; BEAT2 at 0\,ms, 10 samples; \cref{tab:supp_smooth}).

Body-only smoothing lowers jerk by 16 to 17\% in every one of the 17 online E3D-Online rows. FD rises by only 0.03 to 0.04, speech match changes by $-0.002$ to $+0.010$, and the ablation order and the lag are unchanged. On BEAT2, FGD changes within sampling noise.

We found this setting after evaluating on groups 1--7. Adopting it for the main tables would choose a setting on the test groups, so the main tables keep $\sigma{=}2.5$, which was fixed beforehand. Since body-only smoothing shifts every online row by the same amount, no conclusion changes, and a deployed system can use it.
\begin{table}[tb]
\centering
\small
\setlength{\tabcolsep}{3pt}
\begin{tabular}{lcccc}
\toprule
Model, smoothing & Speech $\uparrow$ & FD $\downarrow$ & Jerk & FGD $\downarrow$ \\
\midrule
Online base, $\sigma{=}2.5$ & 0.199 & 3.52 & 2.70 & 0.715 \\
Online base, body 3 & 0.203 & 3.55 & 2.26 & 0.710 \\
\ours, $\sigma{=}2.5$ & 0.332 & 4.51 & 2.57 & 0.730 \\
\ours, body 3 & 0.336 & 4.54 & 2.15 & 0.714 \\
\bottomrule
\end{tabular}
\caption{Body-only smoothing ($\sigma{=}3$ for the body, 2.5 for the hands) against uniform $\sigma{=}2.5$: speech match, FD and jerk (mean over draws) on E3D-Online (groups 1--7, no real-motion seed, 6 samples) and FGD on BEAT2 (0\,ms, 10 samples, so it differs slightly from the 5-sample main tables). It lowers jerk by about 16\% with almost no change elsewhere.}
\label{tab:supp_smooth}
\end{table}

\noindent\textbf{One Model for Any Audio Look-ahead:} We trained one model with a look-ahead embedding for 0, 120, 280 and 520\,ms of audio look-ahead and compared it with dedicated models for each look-ahead (group 0, old decoder; \cref{tab:supp_anyla}).

Neither kind of model improves consistently with more audio look-ahead. The single model scores best at 0\,ms, and the dedicated models peak at 120\,ms and fall back at 280 and 520\,ms.

Within this range, waiting for future audio gives no consistent gain in speech match, but it adds a delay of up to half a second. This supports our choice of zero look-ahead: distillation brings in what the coming speech implies for the motion without any delay ($+0.133$ over the base, main paper Tab.~4). This concerns audio look-ahead only; a decoder that waits for later motion tokens does lower BEAT2 FGD (main paper Sec.~6.3), and we report those rows separately.
\begin{table}[tb]
\centering
\small
\begin{tabular}{lcccc}
\toprule
Look-ahead (ms) & 0 & 120 & 280 & 520 \\
\midrule
One model & 0.430 & 0.398 & 0.418 & 0.415 \\
Dedicated models & 0.404 & 0.433 & 0.405 & 0.406 \\
\bottomrule
\end{tabular}
\caption{Speech match with audio look-ahead on E3D-Online (group 0, old decoder; ranks settings against each other only). Neither one model conditioned on the look-ahead nor dedicated models gain consistently from up to 520\,ms of future audio, so zero look-ahead loses little.}
\label{tab:supp_anyla}
\end{table}

\noindent\textbf{Negative Results:} \Cref{tab:supp_neg} lists the variants we tried and did not keep; none beats the final recipe. They come from two regimes. Regime U uses unseeded runs on groups 1--7 with the causal decoder. Regime S uses older runs on group 0 with the real-motion seed, the old symmetric decoder (167\,ms output look-ahead) and 3 draws. Speech is speech match over all windows.

Several changes to the distillation objective did not help. Off-policy distillation computes the KL on the real motion codes (teacher forcing) instead of on the student's own rollouts. With the guided target, it lags like on-policy distillation ($+33$\,ms) but scores lower. With the plain forward KL, it lags more ($+100$ vs.\ $+67$\,ms) and gives no gain over the base ($-0.006$, $[-0.023, +0.012]$). The reverse KL keeps speech match but moves less (speed 0.76 vs.\ 0.92 of real); in regime S, its weight 0.3 worked best (0.504, against 0.439 for 0.1 and 0.463 for 1).

A different teacher or an added reward did not help either. A softened teacher (temperature 1.3) gives the most realistic motion statistics (speed 0.99 of real), but speech match collapses. TIP token selection, which keeps half of the tokens, lowers speech match and also worsens BEAT2 FGD (0.654 vs.\ 0.603). With GRPO, the speech-match reward stayed flat ($+0.10$ to $+0.15$).

Neither an extra audio input nor a higher sampling temperature helped. The partner's audio as an extra input lowers speech match on listening windows (0.533 vs.\ 0.582; \cref{sec:supp_data}). A higher sampling temperature lowers FD by adding jitter. In an early undistilled model (no seed, top-$p$ 1, 60 windows), raising it from 1.1 to 1.3 lowers FD from 4.72 to 3.32 but raises the jerk ratio from 1.31 to 2.77.

\section{Design History}
\label{sec:supp_history}
These runs chose the recipe: the generator, the audio input, the tokenizer, the training data, the model size, guidance training and BEAT2 training (\cref{tab:supp_design} summarizes the choices without a table of their own). Unless noted, they use E3D-Online group 0 (60 windows, the selection group), the real-motion seed, 3 draws, full-window HuBERT and the old symmetric decoder, so they rank variants against each other and are not comparable to the main tables.

\noindent\textbf{From a Language Model to a Small Generator:} Our first pipeline prompted Llama-3-8B (LoRA) with EnCodec audio tokens to emit motion tokens. It ignored the audio: giving each clip another clip's audio changed validation NLL by less than 0.01, and its NLL matched a model with motion history only (5.10 vs.\ 5.15). A probe, a small transformer with motion history and frame-aligned audio, measured how much each audio input lowers the NLL against the same audio shifted by 5\,s. EnCodec tokens and log-mel carried little signal and continuous HuBERT the most (\cref{tab:supp_probe}).
A frame-aligned HuBERT language model then matched the FD of a small generator, but its motion was generic and jittery (\cref{tab:supp_design}). The 51.7M generator also trains in about 40 min per run, against about 12\,s per step for the language model, so we switched to it. A non-autoregressive masked variant failed (jerk 15 to 21$\times$ real).
\begin{table}[tb]
\centering
\small
\begin{tabular}{lc}
\toprule
Audio input & NLL gain $\uparrow$ \\
\midrule
EnCodec, 8 codebooks & $+0.009$ \\
EnCodec, 2 codebooks & $+0.003$ \\
Log-mel & $+0.001$ \\
HuBERT k-means, 500 units & $+0.012$ \\
HuBERT k-means, 1024 units & $+0.019$ \\
HuBERT-large layer 12, continuous & $+0.054$ \\
\bottomrule
\end{tabular}
\caption{Signal probe for the audio input: NLL gain of a small motion model from a clip's own audio over the same audio shifted by 5\,s. Codec tokens and log-mel carry almost no motion signal, while continuous HuBERT gains the most (on 83\% of clips), so we use continuous HuBERT.}
\label{tab:supp_probe}
\end{table}

\noindent\textbf{Audio Features:} With the final teacher recipe, the continuous EnCodec encoder output in place of HuBERT gives lower speech match on speaking windows and listening windows, at similar FD (\cref{tab:supp_design}; seeded $0.416\pm0.079$, unseeded 0.346). We keep HuBERT.

\noindent\textbf{Motion Tokenizer:} k-means and plain VQ tokenizers were tried first and replaced by RVQ. \Cref{tab:supp_tok} lists the changes that lowered the reconstruction error (root-relative MPJPE, 26 windows unless noted). A finger loss weight of 0.3 gives about 24 to 28\,mm (fingers are not in this metric), and 2048 codes per level give no gain over 1024 (24.7 vs.\ 24.1\,mm). Without heading-relative root orientation the generator cannot know where the person faces. On BEAT2, finger weight 1.0 instead of 0.3 lowers the tokenizer's reconstruction FGD from 0.434 to 0.222 and the generator's test FGD from 0.694 to 0.614 ($g{=}1$, 3 seeded draws).
\begin{table}[tb]
\centering
\small
\setlength{\tabcolsep}{3pt}
\begin{tabular}{lcc}
\toprule
Change & Before & After \\
\midrule
10\,s windows instead of whole clips & 114.7 & 44.8 \\
6D rotations instead of axis-angle & 44.8 & 30.9 \\
4 RVQ levels instead of 2 (3: 29.9) & 42.0 & 25.0 \\
$8{\times}1024$ codes instead of $4{\times}2048$$^\dagger$ & 73.0 & 56.3 \\
Heading-relative root$^\ddagger$ & 233.7 & 159.5 \\
\bottomrule
\end{tabular}
\caption{Motion tokenizer choices: root-relative MPJPE (mm) before and after each change, on 26 windows. $^\dagger$Full data, 300 epochs, 31 windows. $^\ddagger$Error of the unseeded generator, not the tokenizer (static pose: 155.2). Each change lowers the error, so the final tokenizer uses all of them.}
\label{tab:supp_tok}
\end{table}

\noindent\textbf{Training Data:} We went from one 10\,s window per recording (26\,h of about 255\,h) to every window at or above the recording's median loudness (46{,}085 windows, 128\,h), then added the lower loudness half (86{,}229 windows, about 240\,h) and doubled speaking windows. In silent-window tests, the final mix gives the highest speaking speech match and the lowest FD (\cref{tab:supp_silent}). Real motion scores 0.571 on speaking and 0.747 on listening windows. Listening motion is distinctive, so we keep silent windows.
\begin{table}[tb]
\centering
\small
\setlength{\tabcolsep}{3pt}
\begin{tabular}{lccc}
\toprule
Training windows & \shortstack{Speech,\\speaking $\uparrow$} & \shortstack{FD,\\listening $\downarrow$} & FD $\downarrow$ \\
\midrule
All windows & 0.339 & 3.83 & 3.93 \\
Speech share $\ge$0.2 & 0.406 & 4.24 & 3.99 \\
Speech share $\ge$0.4 & 0.422 & 4.03 & 3.98 \\
Speaking $\times$2 & 0.384 & 3.64 & 3.59 \\
Lower loudness half added & 0.429 & 3.62 & 3.49 \\
Both (final) & 0.483 & 3.64 & 3.47 \\
\bottomrule
\end{tabular}
\caption{Choice of training windows, tested on E3D-Online group 0 with the real-motion seed (51.7M model, equal steps, $g{=}3.5$). Adding the lower-loudness half and doubling speaking windows gives the highest speaking speech match and the lowest FD, so the final model uses both.}
\label{tab:supp_silent}
\end{table}

\noindent\textbf{Model Size:} A 142M generator on the same data gives lower speaking speech match than the 51.7M one, the same FD and a higher validation NLL (\cref{tab:supp_design}). We keep 51.7M.

\noindent\textbf{Guidance Training:} Fine-tuning with null-audio dropout 0.1 beats training from scratch with dropout 0.15 on speech match over all windows (0.467 vs.\ 0.439 at $g{=}1.5$), at nearly the same FD, so we fine-tune.

\noindent\textbf{BEAT2 Training:} These runs predate the heading fix ($T{=}1.3$, $g{=}3.5$, finger weight 0.3). Embody~3D pre-training lowers validation NLL and test FGD. Training on all 25 speakers before speaker 2 lowers validation NLL but worsens test FGD, since FGD measures closeness to speaker 2's own style. We therefore train on speaker 2 only, after Embody~3D pre-training; validation NLL is a poor checkpoint picker for this FGD.
\begin{table}[tb]
\centering
\small
\setlength{\tabcolsep}{3pt}
\resizebox{\columnwidth}{!}{%
\begin{tabular}{llcc}
\toprule
Choice & Metric & Rejected & Kept \\
\midrule
Language model vs.\ small generator & FD / jerk ratio & 3.67 / 8.1 & 3.69 / 1.24 \\
 & diversity between clips & 0.47 & 0.82--0.88 \\
EnCodec vs.\ HuBERT audio & speech, speaking / listening & 0.416 / 0.604 & 0.454 / 0.684 \\
 & FD (seeded / unseeded) & 3.39 / 4.02 & 3.42 / 3.78 \\
142M vs.\ 51.7M generator & speech, speaking & 0.321 & 0.429 \\
 & FD / validation NLL & 3.48 / 2.176 & 3.49 / 2.133 \\
Guidance from scratch vs.\ fine-tuned & speech, $g{=}2.5$ / FD & 0.478 / 3.38 & 0.533 / 3.43 \\
BEAT2 from scratch vs.\ pre-trained & val.\ NLL / test FGD & 5.732 / 0.812--0.844 & 5.420 / 0.732--0.758 \\
BEAT2 all speakers vs.\ speaker 2 & val.\ NLL / test FGD & 3.41 / 0.749 & 5.47 / $0.621\pm0.014$ \\
\bottomrule
\end{tabular}}
\caption{Design choices without a table of their own (E3D-Online group 0 with the real-motion seed unless noted; BEAT2 test set). Each row compares the rejected option with the one we kept. The kept option wins on the metric that matters for the task, even where it loses on another one, such as validation NLL for BEAT2 speakers.}
\label{tab:supp_design}
\end{table}

\section{Implementation Details}
\label{sec:supp_impl}
We describe the architecture of each component (\cref{sec:supp_arch}), how it is trained and what it costs (\cref{sec:supp_train}, \cref{tab:supp_hparams}), and how \ours streams and how fast it runs (\cref{sec:supp_runtime}).
\begin{table*}[t]
\centering
\footnotesize
\setlength{\tabcolsep}{4pt}
\begin{tabular}{>{\raggedright\arraybackslash}p{2.2cm}>{\raggedright\arraybackslash}p{5.2cm}>{\raggedright\arraybackslash}p{7.4cm}l}
\toprule
Component & Architecture and data & Optimization & Time \\
\midrule
Motion tokenizer & RVQ autoencoder, 8 levels $\times$ 1024 codes, 15 tokens/s, 315-dim 6D features, hand weight 0.3; 46,085 Embody~3D training windows & 120 epochs (86,520 steps), batch 64, lr $2{\times}10^{-4}$, initialized from an earlier tokenizer & ${\sim}$4\,h$^\ast$ \\
Causal decoder (0\,ms) & On the frozen RVQ codes, no token look-ahead; 86,229 token windows, target: original decoder output, hand weight 0.3 & 8 epochs (10,776 steps), batch 64, lr $10^{-3}$ & 20\,min \\
Offline teacher & Frozen HuBERT-large L12, 4-layer audio encoder, 6-layer frame decoder, depth head over 8 levels; $d{=}512$, 51.7M; 8 context slots; 86,229 windows, speech windows repeated twice (115,733 rows), full-window audio & 18 epochs from scratch, batch 32, lr $3{\times}10^{-4}$, warmup 2000, history dropout 0.2, audio dropout 0.3; then guidance fine-tuning, 3 epochs, lr $10^{-4}$, warmup 200, null-audio rate 0.1 & 94\,min \\
Online base & Same, causal audio mask; then 24k + 24k streamed windows (63,877 rows) & As the teacher (18 + 3 epochs); then streamed fine-tuning, 12 epochs, lr $10^{-4}$, warmup 200, early stopping (patience 3; best epoch 11) & 136\,min \\
Distillation (\ours) & Student: online base on streamed windows; frozen offline teacher on full windows & 3000 steps, batch 24, lr $3{\times}10^{-5}$, warmup 50; forward KL 1 + NLL 0.5; rollouts $T{=}1.3$, $g{=}3.5$; teacher target $g_T{=}3.5$; speech delayed by 3 frames; 10 seeds, weight-averaged & 10 $\times$ ${\sim}$3\,h \\
Decoding (Embody~3D) & Temperature 1.3, top-$p$ 1, adaptive guidance $[2,5]$ from the coarse-level entropy, one-sided Gaussian $\sigma{=}2.5$ & Runtime per 66.7\,ms slot (batch 1): streamed HuBERT 9.3\,ms, generation 7.5\,ms, causal decoder 0.01\,ms; 17.0\,ms with fixed guidance & 16.7\,ms/slot \\
Speech matcher & Linear+GELU, Conv1d (kernel 5), 2-layer transformer ($d{=}256$, 4 heads), mean pooling; HuBERT L12 audio, 6D pose and differences at 15\,fps; 3\,s crops; real training clips (300 held out) & lr $3{\times}10^{-4}$, weight decay 0.05, 64 clips $\times$ 2 crops, symmetric InfoNCE with learned temperature, up to 100 epochs, early stopping after 8, seed 0 & -- \\
\bottomrule
\end{tabular}
\caption{Hyperparameters and training time of every component, all on one NVIDIA L40S GPU (Embody~3D). The final model takes about 38 GPU-hours, most of it in the ten distillation runs that are weight-averaged. $^\ast$From checkpoint timestamps on a shared GPU, excluding the earlier tokenizer it starts from.}
\label{tab:supp_hparams}
\end{table*}

\subsection{Architecture}
\label{sec:supp_arch}
\noindent\textbf{Motion Tokenizer:} A residual-VQ autoencoder encodes 30\,fps motion into 15 tokens per second. The input is 315-dimensional: 6D rotations of root, body and hands, plus root translation. Root heading and position are relative to each window's first frame. The quantizer has 8 levels of 1024 codes each. During training, each step keeps only the first $k{+}1$ of the 8 levels, with $k$ drawn uniformly from 1 to 7 (quantizer dropout); inference uses all 8. BEAT2 uses its own tokenizer with full weight on the hands.

\noindent\textbf{Streamed Speech Encoder:} For every motion slot, a separate pass of the frozen HuBERT-large runs over the audio up to the end of that slot, and we keep layer 12 at 25\,fps. Each 25\,fps frame is taken from the first slot that covers it, so no frame is ever recomputed with later audio.

\noindent\textbf{Causal Token Generator:} A 4-layer audio encoder reads the HuBERT representations. A 6-layer decoder, causal over motion frames, cross-attends to them, and a depth head predicts the 8 RVQ levels of each slot ($d{=}512$, 51.7M trainable parameters). Null-audio dropout of 10\% enables classifier-free guidance. Three models share this architecture:
\begin{itemize}\setlength{\itemsep}{0pt}
\item The offline teacher has no audio mask: it attends to full-window representations, including future speech. It is used only in distillation.
\item The online base has a causal audio mask (slot $t$ sees audio up to $t$). It is trained with the teacher's recipe and then fine-tuned on 48k windows of streamed representations (24k from each training set).
\item \ours is the online base after distillation.
\end{itemize}

\noindent\textbf{Causal Motion Decoder:} The tokenizer's encoder and codebooks are kept, so every token is unchanged. Each token produces its own two frames through a $1{\times}1$ convolution, followed by left-padded convolutions; variants wait for 0, 1 or 2 later tokens. The decoder learns to reproduce the original decoder's output on the generators' token windows, with velocity and acceleration (second-difference) terms. Rendering uses one-sided (past-only) Gaussian smoothing.

\subsection{Training and Compute}
\label{sec:supp_train}
\Cref{tab:supp_hparams} lists the settings of every component. All runs use one NVIDIA L40S (48\,GB) and AdamW, with weight decay 0.05 for the generator and 0.01 for the tokenizer.

\noindent\textbf{Distillation:} Half of the rollout batches are seeded with the first second of real motion. All RVQ levels have equal weight, and the student hears its speech representations 3 frames (120\,ms) late. We use the checkpoint at step 3000. The on-policy validation KL toward a guided target is not comparable to its value at step 0, so it cannot select the checkpoint. On BEAT2, the online model is distilled with plain forward KL for 1500 steps, keeping each run's checkpoint with the lowest validation KL. On BEAT2, whole test recordings are generated as 10\,s windows chained with a 1\,s overlap; a causal heading correction (exponential average of the yaw change, time constant 2\,s, anchored at the real first-frame heading) removes the turn that chaining accumulates, reading only motion already generated.

\noindent\textbf{Compute:} The final model takes about 38 GPU-hours: tokenizer about 4\,h, teacher 1.6\,h, online base 2.3\,h, causal decoder 0.3\,h and distillation about 30\,h (10 seeds of about 3\,h each on a shared L40S, then weight-averaged). The tokenizer time comes from its checkpoint timestamps on a shared GPU and excludes the earlier tokenizer it was initialized from. Pre-training the generator takes about $2.2{\times}10^{17}$ FLOPs, including the frozen HuBERT pass.

\subsection{Streaming and Runtime}
\label{sec:supp_runtime}
\noindent\textbf{Continuous Streaming:} A 10.5\,s window rolls forward by 2\,s. The motion already emitted inside the new window is re-expressed in that window's frame, re-encoded and forced as the prefix, and only the new 2\,s are generated. The difference between the first new frame and the last emitted frame is faded out over the new frames only. Streams start without a real-motion seed. For the results in \cref{sec:supp_stream}, each of the 20 held-out tracks is one person's audio from a held-out conversation.

\noindent\textbf{Runtime:} The Decoding row of \cref{tab:supp_hparams} times each stage on one L40S (batch 1; parts timed separately). \ours needs 16.7\,ms of compute per 66.7\,ms slot, a real-time factor of 0.25, so it runs live with 50\,ms of slack per slot. Adaptive guidance adds no cost over fixed guidance (17.0\,ms).

\end{document}